\documentclass[10pt,twocolumn,letterpaper]{article}

\usepackage[pagenumbers]{cvpr} %
\usepackage{type1cm}
\DeclareFontFamily{OT1}{cmfr}{}
\DeclareFontShape{OT1}{cmfr}{m}{n}{<-> s * [0.94] cmff10}{}

\usepackage{etoolbox}
\patchcmd{\abstract}{\vspace*{12pt}}{\vspace*{4.5pt}}{}{}
\patchcmd{\endabstract}{\vspace*{12pt}}{\par\vspace{12pt}}{}{}

\usepackage{cuted} %

\usepackage{currfile} %

\usepackage{caption} %
\usepackage{subcaption} %
\makeatletter\renewcommand\paragraph{\@startsection{paragraph}{4}{\z@}{1.6ex \@plus.5ex \@minus.2ex}{-1em}{\normalfont\normalsize\bfseries}}\makeatother
\AtBeginDocument{\setlength{\abovedisplayskip}{6pt plus 2pt minus 3pt}\setlength{\belowdisplayskip}{6pt plus 2pt minus 3pt}}
\usepackage{booktabs}

\usepackage{graphicx}
\DeclareGraphicsExtensions{.png,.jpg,.pdf,.ai,.psd}
\def\figurePath{figures/}

\usepackage{enumitem}

\usepackage{soul}

\soulregister\ref7 %
\soulregister\cite7
\soulregister\refFig7
\soulregister\refAlg7
\soulregister\cite7
\soulregister\ref7
\soulregister\pageref7
\soulregister\shortcite7
\soulregister\eg0 %
\soulregister\ie0
\soulregister\etal0

\usepackage{dsfont}

\usepackage{bm}

\usepackage{amsmath}
\usepackage{amsthm}

\usepackage{gensymb}

\usepackage{microtype}

\usepackage{pifont}

\usepackage{threeparttable}

\usepackage{collect}

\usepackage{xspace}
\usepackage{needspace} %

\usepackage{xfrac}

\usepackage{array}

\usepackage{tabularx}

\usepackage{multirow}

\usepackage{wrapfig}

\usepackage{url}

\usepackage[nolist]{acronym}

\usepackage{siunitx}

\usepackage[bold=0.45]{xfakebold}

\usepackage{icomma}

\usepackage{nth}

\usepackage{algorithm}

\usepackage{algpseudocode}

\usepackage{balance}

\usepackage{xr}

\newcommand{\myfigure}[3][t]{%
  \begin{figure}[#1]%
    \centering\includegraphics*[width = \linewidth]{\figurePath#2}%
    \vspace{-2mm}
    \caption{#3}%
    \label{fig:#2}%
  \end{figure}%
}

\newsavebox{\subfigbox}

\newcommand{\mycfigure}[3][-4mm]{%
  \begin{figure*}[htb]%
    \centering\includegraphics*[width = \linewidth]{\figurePath#2}%
    \vspace{#1}
    \caption{#3}%
    \label{fig:#2}%
  \end{figure*}%
}

\newcommand{\mysection}[2]{
\section{#1}\label{sec:#2}}
\newcommand{\mysubsection}[2]{
\subsection{#1}\label{sec:#2}}

\newcommand{\myparagraph}[1]{\noindent\paragraph{#1}}

\newcommand{\refFig}[1]{Fig.~\ref{fig:#1}}
\newcommand{\refTab}[1]{Tab.~\ref{tab:#1}}
\newcommand{\refSec}[1]{Sec.~\ref{sec:#1}}
\newcommand{\refEq}[1]{Eq.~\ref{eq:#1}}
\newcommand{\refAlg}[1]{Alg.~\ref{alg:#1}}

\newcommand{\mymath}[2]{
  \newcommand{#1}{\TextOrMath{$#2$\xspace}{#2}}
}

\usepackage{colortbl}
\definecolor{rankfirst}{RGB}{150,187,221}
\definecolor{ranksecond}{RGB}{196,217,236}
\definecolor{rankthird}{RGB}{229,238,247}
\newcommand{\first}[1]{\cellcolor{rankfirst}#1}
\newcommand{\second}[1]{\cellcolor{ranksecond}#1}
\newcommand{\third}[1]{\cellcolor{rankthird}#1}

\newcommand{\prefstars}[1]{\setbox0\hbox{$^{\star\star}$}\makebox[\wd0][l]{\ifcase#1\or$^{\star}$\or$^{\star\star}$\fi}}
\newcommand{\prefcell}[2][0]{%
  \prefcolor{#2}#2\prefstars{#1}}
\newcommand{\prefcolor}[1]{%
  \ifdim#1pt<49pt
    \ifdim#1pt<15pt
      \cellcolor{negstrong}%
    \else\ifdim#1pt<30pt
      \cellcolor{negmed}%
    \else
      \cellcolor{neglight}%
    \fi\fi
  \else
    \ifdim#1pt>51pt
      \ifdim#1pt>85pt
        \cellcolor{posstrong}%
      \else\ifdim#1pt>70pt
        \cellcolor{posmed}%
      \else
        \cellcolor{poslight}%
      \fi\fi
    \else
      \cellcolor{neutral}%
    \fi
  \fi
}

\newcommand{\nameLoc}{LocalEdit}
\newcommand{\nameLocSpaced}{Local~Edit} %
\newcommand{\nameRelight}{Relighting}
\newcommand{\nameRepose}{Reposing}
\newcommand{\nameReframe}{Reframing}
\InputIfFileExists{fonts/patrickhand/patrickhand}{}{\input{../../fonts/patrickhand/patrickhand}}
\newcommand{\promptfont}{\patrickhand}
\newcommand{\prompt}[1]{{\promptfont #1}}
\ifdefined\TaskNamesOnly \fi

\usepackage[nolist]{acronym}
\begin{acronym}
\acro{dmd}[DMD]{distribution matching distillation}
\acro{envmap}[envmap]{environmental lighting map}
\acro{vlm}[VLM]{vision-language model}
\acro{mllm}[MLLM]{multimodal large language model}
\acro{lora}[LoRA]{low-rank adaptation}
\acro{sh}[SH]{spherical harmonics}
\acro{sota}[SOTA]{state-of-the-art}
\end{acronym}

\newcommand{\task}[1]{\textsc{#1}}
\newcommand{\taskLoc}{\task{\nameLoc}\xspace}
\newcommand{\taskRelight}{\task{\nameRelight}\xspace}
\newcommand{\taskRepose}{\task{\nameRepose}\xspace}
\newcommand{\taskReframe}{\task{\nameReframe}\xspace}

\mymath{\editingModel}{\textsc{G}}
\mymath{\judge}{\textsc{J}}
\mymath{\parameters}{\theta}
\mymath{\ourInit}{\editingModel_\textsc{Init}}
\mymath{\ourModel}{\editingModel_\parameters}
\mymath{\perception}{\Phi}

\mymath{\distModel}{p_\parameters}
\mymath{\distInit}{p_\textsc{Init}}

\mymath{\image}{\boldsymbol{I}}
\mymath{\imageSource}{\image_s}
\mymath{\imageEdited}{\image_e}
\mymath{\instruction}{\boldsymbol{P}}
\mymath{\condition}{\boldsymbol{C}}
\mymath{\numSteps}{K}
\mymath{\stepIdx}{k}

\mymath{\loss}{\mathcal{L}}
\mymath{\lossJudge}{\loss_\judge}
\mymath{\lossDMD}{\loss_\textsc{DMD}}
\mymath{\lambdaJudge}{\lambda_\judge}
\mymath{\divKL}{D_\textsc{KL}}

\definecolor{cvprblue}{rgb}{0.21,0.49,0.74}
\usepackage[pagebackref,breaklinks,colorlinks,allcolors=cvprblue]{hyperref}

\def\clap#1{\hbox to 0pt{\hss#1\hss}}
\def\initials#1{%
  \protect\clap{\smash{\raisebox{1.4ex}{%
    \tiny\textsf{\textit{~~#1}}}}}}

\makeatletter
\newcommand{\NOTE}[3]{%
  \protect\@ifundefined{hidecomments}{%
    \strut{\color{#2}\initials{#1}%
    \protect{{\small$\lfloor$}#3{\small]}}}%
  }{}%
}
\makeatother

\definecolor{MFColor}{RGB}{0, 90, 255}
\definecolor{TRColor}{RGB}{180, 0, 255}
\definecolor{CLColor}{RGB}{255, 110, 0}
\definecolor{IGColor}{RGB}{0, 210, 190}
\definecolor{AFColor}{RGB}{255, 20, 90}
\definecolor{SSColor}{RGB}{0, 170, 40}

\def\eg{e.g\onedot}  \def\vs{vs\onedot}
\def\ie{i.e\onedot} 

\def\etal{et al\onedot}

\title{A Judge Is All You Need: Adding Control to Editing Models without Paired Data}

\author{
    Chen\,Liu$^{1,2,}$\thanks{Work done during an internship at Adobe Research.}
    \;
    Michael\,Fischer$^{1}$
    \;
    Iliyan\,Georgiev$^{1}$
    \;
    Anna\,Fr{\"u}hst{\"u}ck$^{1}$
    \;
    Tobias\,Ritschel$^{2}$
    \;
    Sam\,Sartor$^{1}$
    \\[0.5em]
    $^{1}$Adobe Research
    \qquad
    $^{2}$University College London
}

\begin{document}
\addtocontents{toc}{\protect\setcounter{tocdepth}{-1}}
\makeatletter
\pretocmd{\@maketitle}{\def\@makefnmark{\@textsuperscript{\normalfont\@thefnmark}}}{}{}
\apptocmd{\@maketitle}{%
\begin{center}
  \vspace{-1.5mm}
  \iftoggle{cvprfinal}{\vspace{-12pt}}{}%
  \includegraphics[width=\linewidth]{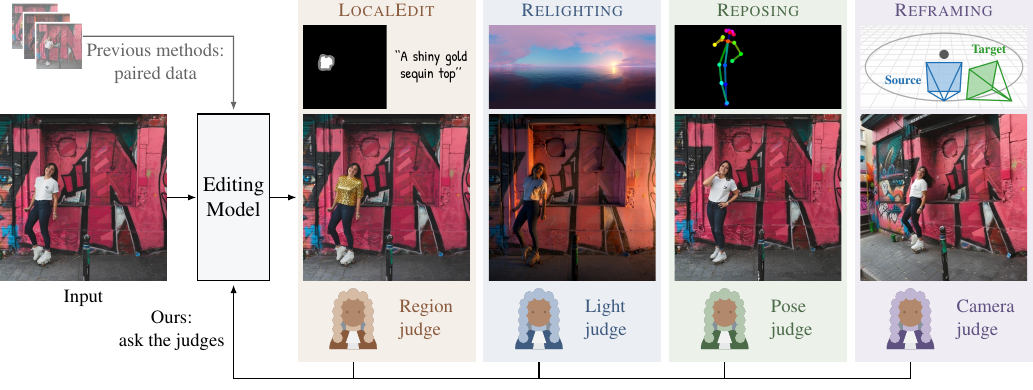}
  \vspace{-1.5em}
  \captionof{figure}{
    One input image edited under four condition modalities, each supervised not by paired data but by a judge for that condition.
  }
  \label{fig:Teaser}
\end{center}
}{}{}
\makeatother
\maketitle

\begin{abstract}
Modern image-editing models produce high-quality results from source images and text prompts, but text alone provides limited control over properties like lighting or pose.
Adding such controls typically means training on paired source and edited images, which may not exist or may require expensive, task-specific pipelines.
We propose a general framework for adding new control modalities to pre-trained image editing models without paired data.
Our key insight is to replace supervision from ground-truth edits with two complementary objectives: a judge that measures whether a generated edit satisfies the target condition, and a distribution-matching regularizer that preserves the pre-trained model's realism.
We build our judges on off-the-shelf models (e.g., a pose estimator) and use their predictions to provide differentiable feedback for fine-tuning the editing model.
We demonstrate this framework across four distinct control modalities: mask-localized editing, lighting, human pose, and camera viewpoint.
On in-the-wild images, our method outperforms task-specific models trained with paired data; applied zero-shot, it performs on par on specialized datasets.
A user study confirms that our edits are on par with or preferred over those of task-specific and general-purpose editing baselines.
\iftoggle{cvprfinal}{\urlstyle{same}Project page: \url{https://ryushinn.github.io/judge-edit/}}{} %

\end{abstract}

\mysection{Introduction}{intro}

Controllability, a crucial feature of a good editing model, has mostly been achieved with text prompts in recent image editing work \cite{labsFLUX1KontextFlow2025, labsFLUX2FrontierVisual2025, wuQwenImageTechnicalReport2025, zhaoQwenImage20TechnicalReport2026, songJoyAIImageAwakingSpatial2026, liuStep1XEditPracticalFramework2025, Ideogram40}.
While text excels at semantic controls, it falls short in providing precise signals for spatially-varying conditions (\eg, editing masks) or physical quantities (\eg, lighting, pose, camera viewpoints).
For concepts that text can barely describe, users may prefer to express their intent through another condition modality.

Previous works add new condition modalities by fine-tuning on paired source images, edited images, and corresponding conditions \cite{sartorOverpaintingLocalizedContextaware2026,zhangScalingIntheWildTraining2025,songJoyAIImageAwakingSpatial2026}.
Unfortunately, paired datasets are difficult to scale.
Their data pipelines require careful design, specialized heuristics, and even manual labor.
In particular, it is difficult to acquire real-world image twins of the same scene under different conditions, so data collection mostly relies on synthetic data or on previous editing models, inheriting the limitations of each.
Moreover, since each pipeline is tailored to its specific condition, this work must be repeated for every new modality.

In this work, we propose a new unified training paradigm for controllable image editing that is scalable to a wide range of conditions (\refFig{Teaser}).
Our key insight is to eliminate the need for paired data by supervising the editing model with off-the-shelf estimators that assess whether generated images satisfy the target condition.
Specifically, each such \emph{judge} is a pre-trained model that estimates the condition of interest from an image, such as a pose estimator for reposing, and the guidance is computed as the error between the target condition and the condition the judge reads out from the edited image.
The guidance loss alone, however, does not ensure realistic edits, as the editing model can easily overfit to it and produce unrealistic images.
Following NP-Edit \cite{kumariLearningImageEditing2026}, we thus further regularize the editing model with a \ac{dmd} loss \cite{yinOneStepDiffusionDistribution2024, yinImprovedDistributionMatching2024}.

We evaluate our method on four common controllable editing tasks: localized editing, relighting, reposing, and reframing. To demonstrate its generality, we refrain from developing new judges, and instead repurpose off-the-shelf estimators in every case.

Our contributions are summarized as follows:
\begin{itemize}
    \item We propose a training paradigm for controllable image editing that supervises the model via judges based on off-the-shelf estimators, eliminating the need for paired edits under the new condition.
    \item We show that this paradigm applies to distinct condition modalities, \ie, masks, environment maps, poses, and camera viewpoints.
    \item We conduct extensive experiments showing that our method performs on par with models trained with paired data, and even surpasses them in some cases.
\end{itemize}

\mysection{Related Work}{related}
\myparagraph{Text-prompted and multi-reference image editing.}
The \ac{sota} image editing models \cite{labsFLUX1KontextFlow2025, labsFLUX2FrontierVisual2025, wuQwenImageTechnicalReport2025, zhaoQwenImage20TechnicalReport2026, songJoyAIImageAwakingSpatial2026, liuStep1XEditPracticalFramework2025, Ideogram40} are image diffusion models conditioned on the text instruction of the desired edit and one or multiple reference images as the source of the edit.
The common use case is to describe the edit in text and provide the source image as the reference, \eg, for addition, removal, replacement, or stylization, and multiple reference images further enable compositional merging, attribute transfer, and multi-object interaction.
With large-scale data and multi-stage training, these models produce high-quality edits that fulfill the text instruction while being faithful to the reference images.
However, precise controllability remains a challenge for these models.
For example, illuminating a source image with an \ac{envmap}, a relighting task that users often request, is not well supported: text cannot describe lighting quantities precisely, and without paired data the model cannot learn to interpret the \ac{envmap} as a reference image.

\myparagraph{Precise controllability for image editing.}
To support precise controllability, prior works curate a dataset for each new condition modality.
For relighting, IC-Light \cite{zhangScalingIntheWildTraining2025} scales training to millions of samples by mixing in-the-wild images, whose illumination is altered by synthetic appearance degradations, with 3D-rendered and light-stage data, and imposes a consistent light transport constraint to make this heterogeneous data usable.
For localized edits, Overpainting \cite{sartorOverpaintingLocalizedContextaware2026} generates candidate image pairs with existing language-based editing models, curates the usable pairs, and extracts a trimap from each pair to indicate which pixels must, may, or must not be edited.
For reframing, JoyAI \cite{songJoyAIImageAwakingSpatial2026} renders 3D scenes in Blender under systematically sampled camera yaw, pitch, and distance, yielding paired images for orbiting, tilting, and zooming the viewpoint.
However, such pipelines are hand-crafted for a single modality and do not generalize to others, rely heavily on synthetic data with a domain gap to real photographs, or are bounded by the capability of the generative models used to synthesize the pairs.
Beyond data curation, these methods usually also need a dedicated network architecture to ingest the new condition, \eg, Overpainting combines joint attention with Teamwork \cite{sartorTeamworkCollaborativeDiffusion2025}, \ie, low-rank adaptors applied at the same pixel position across all image streams.

\myparagraph{Feedback-guided learning.}
Post-training with quantitative feedback has significantly improved large language models, and recent works bring this idea to vision.
Reward fine-tuning \cite{clarkDirectlyFineTuningDiffusion2024, prabhudesaiAligningTexttoImageDiffusion2023, xuImageRewardLearningEvaluating2023} back-propagates differentiable rewards through text-to-image sampling, and training-free guidance \cite{bansalUniversalGuidanceDiffusion2024, yuFreeDoMTrainingFreeEnergyGuided2023, luoReadoutGuidanceLearning2024} applies such gradients at every sampling step.
ControlNet++ \cite{liControlNetImprovingConditional2024} penalizes the error between an input condition and its re-estimate by a frozen perception network, but relies on a diffusion loss on ground-truth images, which editing lacks for a new condition.
Most related to ours, NP-Edit \cite{kumariLearningImageEditing2026} trains a few-step editing model without editing pairs, using a \ac{vlm} judge that scores instruction following and content preservation to provide direct gradients, with a \ac{dmd} loss keeping outputs realistic.
ByG \cite{tewelBootstrapYourGenerator2026} is instead self-guided: it extracts instruction-following cues from the frozen base generator and optimizes cycle-consistency losses on clean predictions.
ReasonX \cite{dirikReasonXMLLMGuidedIntrinsic2026} fine-tunes intrinsic decomposition on unlabeled images with GRPO \cite{shaoDeepSeekMathPushingLimits2024}, rewarding agreement with the relative comparisons of a \ac{mllm} judge.
Unfortunately, none of these editing methods offers any control besides text.
Inspired by NP-Edit, we add control to editing models via differentiable feedback from judges, which are perception networks of the condition, and amortize it into a few-step model that needs no guidance at inference.

\myparagraph{Few-step diffusion distillation as regularizer.}
\ac{dmd} \cite{yinOneStepDiffusionDistribution2024, yinImprovedDistributionMatching2024} distills a diffusion model into a few-step one by matching their output distributions rather than individual samples.
NP-Edit repurposes it as a regularizer against reward hacking in feedback-guided training, keeping outputs close to a pre-trained text-to-image model.
We adopt the same regularizer, but with a pre-trained editing model as the prior (\refSec{regularization}).

\mysection{Method}{method}
\myfigure{pipeline}{Overview of our training paradigm, shown for \taskRepose.
The editing model \ourModel is the only trainable component with two losses \lossJudge and \lossDMD.
Dashed arrows indicate that \instruction and \condition may be derived from \imageSource during training (\refTab{tasks}).}
To add control to an editing model, we set up a conditional generation problem, where an editing model \ourModel produces an edited image \imageEdited from a source image \imageSource, a text prompt \instruction, and a target condition \condition that \imageEdited should adhere to:
\begin{equation}
\imageEdited = \ourModel(\imageSource, \instruction, \condition).
\label{eq:formulation}
\end{equation}

An overview of our method is shown in \refFig{pipeline}.
We fine-tune \ourModel from a pre-trained text-prompted editing model \ourInit, which takes only \imageSource and \instruction as inputs.
Our training objective consists of two terms, the judge loss $\lossJudge$ and DMD loss $\lossDMD$. We do not utilize a diffusion or flow-matching loss, since that would require ground-truth outputs.
We define the judge loss as
\begin{equation}
  \lossJudge = \judge(\imageSource, \imageEdited, \condition),
  \label{eq:judge}
\end{equation}
where a specific judge may depend on only a subset of these inputs.
The judge \judge measures differentiably how well the edited image satisfies the target condition and varies for different condition modalities, \eg, for reposing, we build the judge on a pose estimator (\refSec{judge}).
Second, to ensure that the edited image is realistic and fulfills the edit instruction, we combine the judge loss with a distributional regularization loss, defined as the KL divergence between the output distribution of \ourModel and that of the frozen \ourInit:
\begin{equation}
  \lossDMD = \divKL\big(\distModel(\imageEdited \mid \imageSource, \instruction) \,\|\, \distInit(\imageEdited \mid \imageSource, \instruction)\big).
  \label{eq:dmd}
\end{equation}
\myfigure{joint}{Our key insight.
A desired edit (star) must both follow the edit instruction given the source image (edit axis) and adhere to the target condition (control axis).
Previous methods supervise the joint distribution with paired samples (squares); we supervise each axis separately (circles).}
We detail this editing prior and the optimization of \lossDMD in \refSec{regularization}.
As \refFig{joint} illustrates, these two terms remove the need for paired data: samples from the joint distribution are expensive to collect, whereas each term needs samples only from one marginal, which is far more accessible.
The judge supervises the control axis, and \ac{dmd} regularization the edit axis.
Overall, our training objective is:
\begin{equation}
  \loss = \lambdaJudge \lossJudge + \lossDMD,
  \label{eq:total}
\end{equation}
where \lambdaJudge balances the control axis against the edit axis.

\mysubsection{Judge Supervision}{judge}
All of our judges follow a common design: each is built on a pre-trained perception network \perception that predicts the condition from an image, and scores an edit by comparing the condition predicted from the edited image with the target condition.
We describe the condition and the judge of each task below, summarize them in \refTab{tasks}, and provide further details in \refSec{judgedetails}.

\myparagraph{\nameLocSpaced.}

This task localizes a text-prompted free-form edit with a user-drawn trimap $\condition \in \{0, 0.5, 1\}^{H \times W}$, where white pixels must change, black pixels must be preserved, and gray pixels may change at the model's discretion \cite{sartorOverpaintingLocalizedContextaware2026}.
Combining a random region with a random instruction rarely forms a semantically meaningful, \emph{realizable} edit (\eg, ``add a sofa'' over a person's face).
We therefore draw the region first and let a \ac{vlm} write an instruction that fits it.
The region is a segmented object, a segmented surface such as a wall or the sky, or the background, and its kind and the edit type decide the trimap, \eg, a removed object is white, while an added object is a gray area in which it may appear.
The trimap is fed to the editing model as a single-channel map.

\textbf{Judge.} The judge compares the source and edited images using upsampled DINOv3 features \cite{simeoniDINOv32025}, which capture fine-grained, semantic image content.
It enforces change in white pixels and preservation in black pixels, while leaving gray pixels unconstrained.
Since the target of the preserved region is known exactly, it is also supervised directly in pixel space, yielding a sharper preservation signal that cannot exploit the blind spots of the perception network.

\myparagraph{\nameRelight.}
\nameRelight{} changes the illumination of a scene while preserving its geometry and materials, given a target \ac{envmap} (an HDR equirectangular panorama) as condition \condition.
We sample it from a dataset of real HDR \acp{envmap}, apply a random rotation about the vertical axis, normalize it to unit mean luminance, and scale it by a random exposure drawn log-uniformly from $[0.1, 2.5]$.
Following UniLight \cite{zhangUniLightUnifiedRepresentation2025}, the panorama is fed to the editing model as a 9-channel map that stacks its Reinhard-tonemapped LDR image, its normalized log radiance, and the per-pixel lighting direction.

\textbf{Judge.} We use the frozen image encoder of UniLight as a judge, due to its holistic lighting understanding and its dedicated head that predicts \ac{sh} coefficients for arbitrary images.
The judge predicts the degree-3 \ac{sh} coefficients of the lighting in the edited image and compares them to the target coefficients, obtained by projecting the target \ac{envmap} onto the same \ac{sh} basis.

\myparagraph{\nameRepose.}
The goal of this task is to edit the pose of a person in a source image, given the target pose $\condition \in \mathbb{R}^{18 \times 2}$, \ie, the normalized 2D image coordinates of the 18 OpenPose keypoints.
We construct realizable target poses from the source itself: we fit SMPL \cite{loperSMPLSkinnedMultiperson2015} to the person, perturb its skeleton in 3D, and project it back to 2D keypoints with the source camera.
The target pose is fed to the editing model as a 21-channel map, \ie, the color-coded OpenPose skeleton image and a Gaussian heatmap per keypoint.

\textbf{Judge.} The judge is built on ViTPose \cite{xuViTPoseSimpleVision2022}, which predicts per-keypoint heatmaps from a crop around the person in the edited image.
The judge decodes the heatmaps into keypoints with a differentiable soft-argmax and penalizes their confidence-weighted squared distance to the target keypoints.

\myparagraph{\nameReframe.}
The goal of this task is to re-render a given scene from a new viewpoint, given the target camera pose relative to the source view as condition \condition.
As no camera annotation of the source image is needed, we assume that the source camera orbits the main object and sample a plausible new camera on this orbit, with small perturbations of its distance and orientation.
The relative pose is fed to the editing model as a 6-channel Plücker ray map, \ie, the per-pixel ray directions and moments of the target camera expressed in the source camera frame.

\textbf{Judge.} We build the judge on Reloc3r \cite{dongReloc3rLargeScaleTraining2025}, which regresses the relative pose between the source and edited images.
The judge penalizes the geodesic rotation error and, since the scale of a scene is ambiguous from a single image, only the angular error between the translation directions.

\begin{table*}[t]
    \caption{Editing task overview.
    We list the target condition \condition (its modality, how it is created during training, and the map fed to the editing model), the text instruction (full text in appendix), and the perception network \perception on which the judge supervising the edit is built.}
    \vspace{-3mm}
    \centering
  \footnotesize
  \setlength{\tabcolsep}{4pt}
  \renewcommand{\arraystretch}{0.9}
  \newcolumntype{L}[1]{>{\raggedright\arraybackslash\hsize=#1\hsize}X}
  \begin{tabularx}{\textwidth}{@{}l l l l X r@{}}
    \toprule
    \textbf{Task} & \textbf{$\boldsymbol{C}$'s modality} & \textbf{$\boldsymbol{C}$'s sampling} & %
    \textbf{Input map} & \textbf{Text instruction (abbreviated)}%
    & \textbf{Judge's \perception} \\
    \midrule
    \task{\nameLoc} & Trimap
      & $\sim\mathrm{Segment}(\text{source})$
      & Trimap
      & $\sim\mathrm{VLM}(\text{source})$
      & DINOv3 \cite{simeoniDINOv32025} \\
    \addlinespace[0.5em]
    \task{\nameRelight} & Panorama
      & $\sim$ envmap dataset
      & Panorama
      & \prompt{Relight; preserve scene and materials.}
      & UniLight \cite{zhangUniLightUnifiedRepresentation2025} \\
    \addlinespace[0.5em]
    \task{\nameRepose} & Pose
      & $\sim\mathrm{project}(\mathrm{perturb}(\mathrm{SMPL}(\text{source})))$
      & Pose map
      & \prompt{Change only the pose of the person.}
      & ViTPose \cite{xuViTPoseSimpleVision2022} \\
    \addlinespace[0.5em]
    \task{\nameReframe} & Camera pose
      & $\sim\mathrm{orbit}()$
      & Plücker ray map
      & \prompt{Change to a plausible camera angle.}
      & Reloc3r \cite{dongReloc3rLargeScaleTraining2025} \\
    \bottomrule
  \end{tabularx}
  \label{tab:tasks}
\end{table*}

\mysubsection{Distribution Matching with Editing Prior}{regularization}
Optimized alone, the judge loss \lossJudge (\refEq{judge}) invites \emph{reward hacking}, \ie, unnatural patterns that the perception network maps to the target condition.
\lossDMD (\refEq{dmd}) counters this by keeping \ourModel close to \ourInit, which, unlike the text-to-image prior of NP-Edit \cite{kumariLearningImageEditing2026}, is itself an editing model of realistic edits of \imageSource that follow \instruction.

Following \ac{dmd} \cite{yinOneStepDiffusionDistribution2024, yinImprovedDistributionMatching2024}, the gradient of \refEq{dmd} with respect to the trainable parameters \parameters is approximated as
\begin{equation}
  \nabla_\parameters \lossDMD \approx \mathbb{E}_{t, \boldsymbol{\epsilon}} \Big[ w_t \big( \hat{\image}_\text{fake}(\image_e^t) - \hat{\image}_\text{real}(\image_e^t) \big) \frac{\partial \imageEdited}{\partial \parameters} \Big],
  \label{eq:dmd_grad}
\end{equation}
where $\image_e^t = (1 - t) \imageEdited + t \boldsymbol{\epsilon}$ is the edited image noised to a random timestep $t \in (0, 1)$ with $\boldsymbol{\epsilon} \sim \mathcal{N}(\boldsymbol{0}, \boldsymbol{I})$, $w_t$ is a timestep-dependent weight, and $\hat{\image}_\text{real}$ and $\hat{\image}_\text{fake}$ are the clean images predicted from $\image_e^t$ by \ourInit and by an auxiliary model $\editingModel_\phi$, respectively.
The auxiliary model is initialized from \ourInit and trained online on the edited images with flow matching, tracking the output distribution of \ourModel.
Crucially, since \ourInit cannot interpret \condition, $\editingModel_\phi$ is likewise trained without \condition, and thus learns this distribution marginalized over \condition, \ie, $\distModel(\imageEdited \mid \imageSource, \instruction) = \mathbb{E}_{\condition}\big[\distModel(\imageEdited \mid \imageSource, \instruction, \condition)\big]$ in \refEq{dmd}.
\lossDMD therefore regularizes only the edit axis of \refFig{joint}, leaving the control axis to the judge.

\mysubsection{Implementation Details}{implementation}
Our model \ourModel is implemented as a frozen pre-trained image editing model \ourInit with a trainable \ac{lora} \cite{huLoRALowRankAdaptation2022}.
We use FLUX.2 Klein \cite{labsFLUX2KleinInteractive2026} as \ourInit and train a separate 64-rank \ac{lora} for each task.
The auxiliary model $\editingModel_\phi$ is likewise implemented as \ourInit with a separate trainable 32-rank \ac{lora}.

FLUX supports multiple image streams via a 3D positional encoding whose third dimension is the image index.
For target conditioning, we add an image stream for the condition map described in \refSec{judge}.
We also train a lightweight condition encoder for each task, as condition maps usually differ from RGB images in their number of channels and value ranges.

During training, we adopt the backward-simulation unroll strategy of \citet{yinImprovedDistributionMatching2024}, \ie,
we sample a step index $\stepIdx$ uniformly from the $\numSteps$-step inference schedule $t_1 > \dots > t_\numSteps$,
run \ourModel from pure noise through the first $\stepIdx-1$ steps without gradients, and back-propagate \refEq{total} only through the $\stepIdx$-th step, whose clean prediction serves as \imageEdited.
This way, each step is trained on inputs drawn from the model's own sampling trajectory, as encountered at inference, while the memory cost stays that of a single forward pass.
At inference, we run \ourModel for all $\numSteps=4$ steps of the same schedule.

\mycfigure[-2mm]{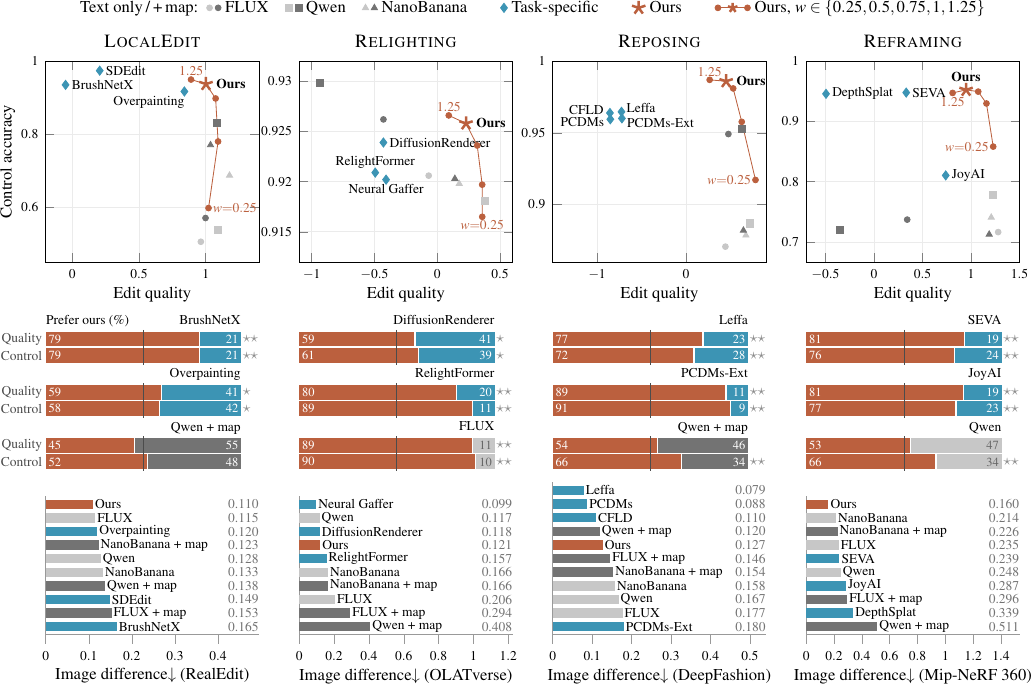}{
    Quantitative comparison, one column per task.
    \emph{Top:} Edit quality versus control accuracy, ours at different inference \ac{lora} weights $w$ ($\ast$: default $w=1$); top right is better.
    \emph{Middle:} User-study preferences on quality and control, in percent; stars mark significance ($\star$: $p<0.1$, $\star\star$: $p<0.01$).
    \emph{Bottom:} Image difference to the ground truth on established test sets, sorted from best (top) to worst.
}

\begin{figure*}[p]
  \begin{minipage}[t][\dimexpr\textheight-2pt\relax][s]{\linewidth}
  \centering\includegraphics[width=\linewidth]{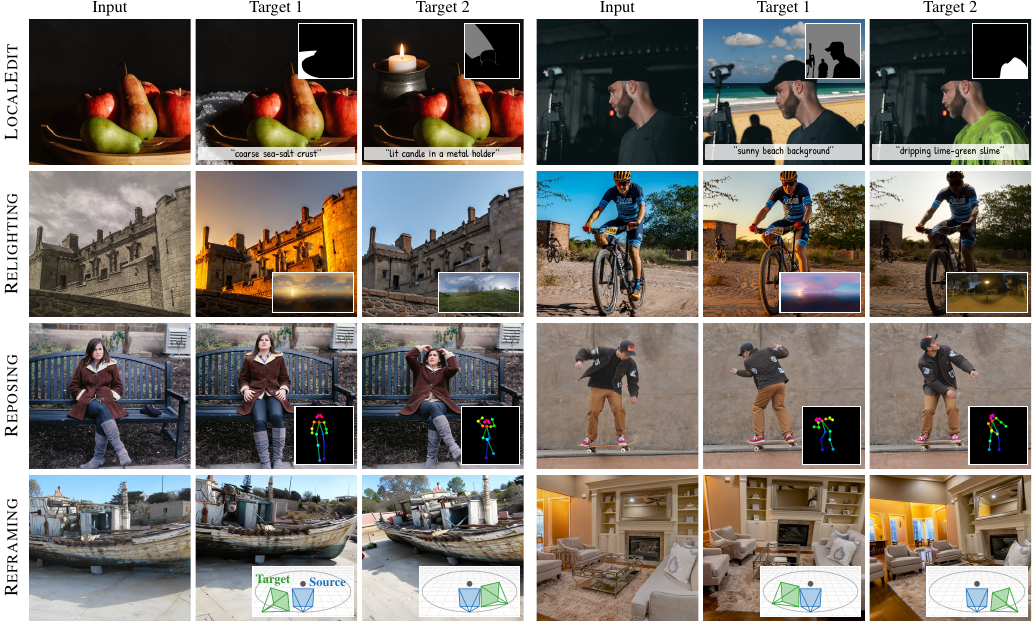}
  \caption{Our results on in-the-wild images, each input edited under two target conditions shown as insets.}
  \label{fig:qualitative}
  \vfill
  \centering\includegraphics[width=\linewidth]{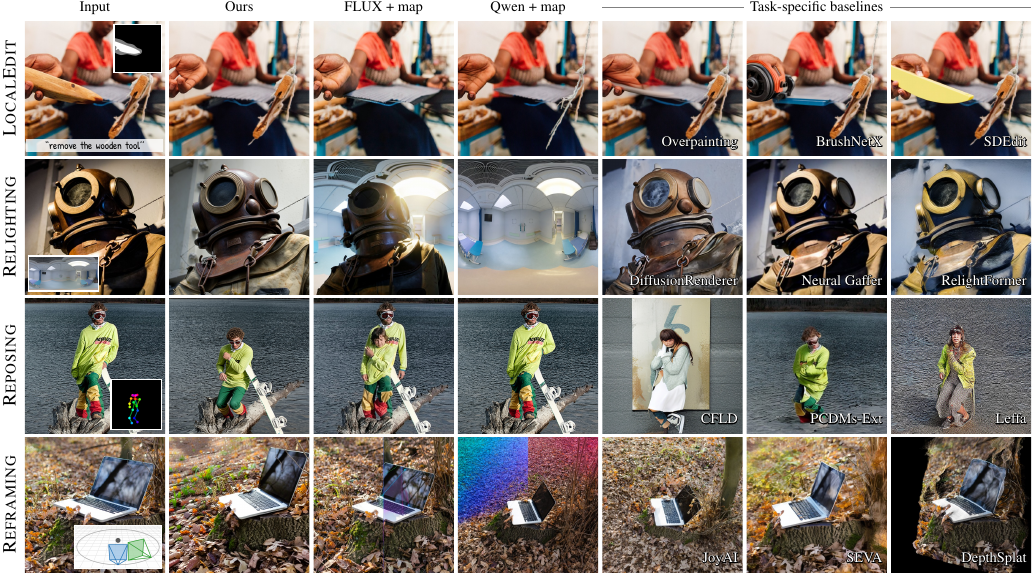}
  \caption{Comparison on in-the-wild images with general baselines given the condition map (+ map) and three task-specific baselines per task. The target condition is an inset on the input.}
  \label{fig:comparison}
  \end{minipage}
\end{figure*}

\begin{figure}[tbp]
  \centering\includegraphics[width=\linewidth]{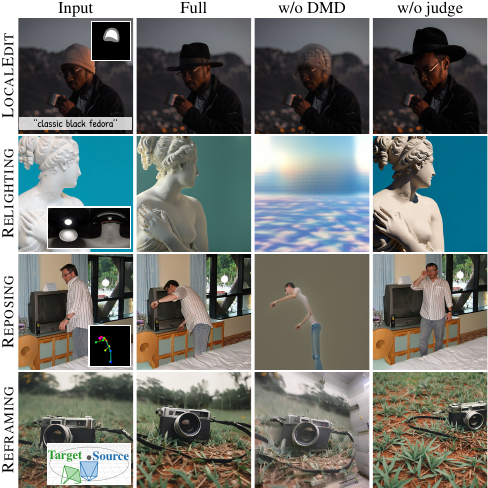}
  \caption{Ablation of our two losses, trained with one loss switched off.
  With both losses (Full), edits are both realistic and faithful to the target condition (inset on the input).
  Without the \ac{dmd} loss, the model exploits the judge and produces unrealistic images: smeared textures, or a generic template.
  Without the judge loss, the edits stay realistic but ignore the condition.}
  \label{fig:ablation}
\end{figure}

\mysection{Experiments}{experiments}
We evaluate on all four tasks and ablate our two losses in \refFig{ablation}; test-set details, additional metrics, per-set results, and a quantitative ablation are in \refSec{datadetails} and \refSec{results}.

\paragraph{Data.}
Each task is trained on source images alone, all of them real photographs, with target conditions sampled as in \refSec{judge}:
Photo Concept Bucket \cite{PhotoConceptBucket} stock photos for \taskLoc and \taskRelight, the latter with real environment maps from Open HDRI 1K \cite{OpenHDRI1K};
single-person crops from COCO \cite{linMicrosoftCOCOCommon2014} for \taskRepose;
and ImageNet-1K \cite{dengImageNetLargescaleHierarchical2009} for \taskReframe.
Each task has two test sets: an in-the-wild set of held-out source images with one target condition each, sampled as in training, and an established benchmark: OP-180 \cite{sartorOverpaintingLocalizedContextaware2026} (trimaps only), OLATverse \cite{zhouOLATverseLargescaleRealworld2025}, DeepFashion \cite{liuDeepFashionPoweringRobust2016}, and Mip-NeRF 360 \cite{barronMipNeRF360Unbounded2022}, respectively.
No established benchmark for localized editing has human-made ground truth, so we build one, RealEdit-100, from 100 RealEdit \cite{sushkoRealEditRedditEdits2025} requests, deriving each trimap from where the person's edit changes the source (details in \refSec{realedit}).

\paragraph{Baselines.} The \emph{general} baselines are pre-trained text-prompted editing models, \ie, FLUX.2 Klein \cite{labsFLUX2KleinInteractive2026}, Qwen-Image-2.1 \cite{qwenQwenImage212026}, and NanoBanana 2 \cite{googleGemini31Flash2026} (hereafter FLUX, Qwen, and NanoBanana), run with a detailed text prompt, alone or with the condition map as an additional reference image (+ map).
The \emph{task-specific} baselines are designed for their task, and all but SDEdit are trained on paired data:
for \taskLoc, SDEdit \cite{mengSDEditGuidedImage2022}, BrushNetX \cite{liBrushEditAllInOneImage2025}, and Overpainting \cite{sartorOverpaintingLocalizedContextaware2026};
for \taskRelight, Neural Gaffer \cite{jinNeuralGafferRelighting2024}, DiffusionRenderer \cite{liangDiffusionRendererNeural2025}, and RelightFormer \cite{wangRelightFormerFeedforwardGenerative2026};
for \taskRepose, CFLD \cite{luCoarsetoFineLatentDiffusion2024}, PCDMs and its later release also trained on TikTok videos, PCDMs-Ext \cite{shenAdvancingPoseGuidedImage2024}, and Leffa \cite{zhouLearningFlowFields2025};
for \taskReframe, JoyAI \cite{songJoyAIImageAwakingSpatial2026}, SEVA \cite{zhouStableVirtualCamera2025}, and DepthSplat \cite{xuDepthSplatConnectingGaussian2025}.

\paragraph{Metrics.}
We mainly evaluate two dimensions.
\emph{Edit quality} measures how well the edit follows the instruction and preserves the source, and is scored by EditReward \cite{wuEditRewardHumanAlignedReward2026}.
\emph{Control accuracy} measures how well the edit adheres to the target condition: we estimate the realized condition from the edit and compare it to the target, which yields a score in $[0,1]$.
To avoid biasing the evaluation towards our training, the estimates come from perception networks independent of our judges.
Concretely, the score is the macro F1 score between the trimap, ignoring gray, and the binarized edit mask from the BiRefNet \cite{zhengBilateralReferenceHighResolution2024} used by Overpainting for \taskLoc;
SSIM between renderings of a ball under the target lighting and under the lighting estimated by DiffusionLight-Turbo \cite{chinchuthakunDiffusionLightTurboAcceleratedLight2026}, averaged over a diffuse and a glossy material, for \taskRelight;
one minus the normalized keypoint distance of RTMPose \cite{jiangRTMPoseRealTimeMultiPerson2023} for \taskRepose;
and one minus the normalized camera error of VGGT \cite{wangVGGTVisualGeometry2025} for \taskReframe.
The camera error is the geometric mean of the angular errors in rotation and translation direction, normalized by $180\degree$.
We average each metric over the two test sets of a task, and measure image difference to ground truth with DreamSim~ \cite{fuDreamSimLearningNew2023}.

\mysubsection{Qualitative Results}{qualitative}
As shown in \refFig{qualitative}, our edits follow the target condition on all four tasks, while preserving the content of the source that the condition does not control.
For \taskLoc, edits stay within the trimap, \eg, the candle is placed inside the gray region, and the beach replaces the background around everything the trimap marks black, \ie, the man, the camera rig, and even a dim person in the background.
For \taskRelight, the same castle receives warm, grazing light under a sunset and soft daylight under a clear sky, and the cyclist turns into a silhouette backlit by a street lamp at night, with geometry and materials unchanged.
For \taskRepose, the people follow the target skeletons, including large changes such as raising both hands to the head, while keeping their identity, clothing, and the background.
For \taskReframe, the camera orbits the boat and the living room as requested, generating plausible content that is unseen in the source.

In \refFig{comparison}, the general baselines often misinterpret the condition map: for \taskRelight, FLUX composites the diving helmet into the hospital room of the environment map and Qwen returns the panorama itself; for \taskReframe, both leak the colors of the ray map and miss the target camera;
for \taskRepose, FLUX inserts a second person, and Qwen keeps the source pose;
for \taskLoc, both also remove the unmarked tool on the right.

The task-specific baselines fail in different ways outside their training domain.
For \taskLoc, Overpainting leaves a gray smear, BrushNetX inserts a power tool, and SDEdit keeps the yellow fill of its input, whereas ours removes only the marked tool.
For \taskRelight, where the input is lit warmly from the front left and the target is a cool ceiling light from the upper right, ours lights the helmet from the upper right and shades its left side, whereas DiffusionRenderer keeps the front lighting and turns the suit into gray leather, Neural Gaffer barely changes the lighting, and RelightFormer changes the material to yellow rather than the lighting.
For \taskRepose, CFLD and Leffa, trained on DeepFashion, replace both the person and the background, and PCDMs-Ext drops the log and the snowboard, leaving the person standing in the lake.
For \taskReframe, JoyAI misses the target camera, while SEVA and DepthSplat reach it at the cost of a blurry background and black holes, respectively.

\mysubsection{Quantitative Results}{quantitative}
\refFig{results} (top) reveals a trade-off between edit quality and control accuracy, yet on no task does a baseline dominate our method in both.

\myparagraph{Task-specific baselines.}
Our edit quality exceeds that of every task-specific baseline on every task, although most are trained with paired data.
Our control accuracy also exceeds all task-specific baselines, except for SDEdit on \taskLoc, which pays for it with a far lower edit quality.

\myparagraph{General baselines.}
Pre-trained editing models given only text reach a high edit quality, \eg, Qwen exceeds ours on all tasks, but follow the condition poorly.
The condition map raises their control accuracy on \taskLoc and \taskRepose, still below ours, but barely on \taskReframe, where their camera error stays above $40\degree$.
On \taskRelight, where all methods lie in a narrow range of control accuracy, only FLUX and Qwen with the map exceed ours, but their score is inflated: they paste the \ac{envmap} into the image (\refFig{comparison}), so the chrome ball inpainted by DiffusionLight-Turbo reflects the target itself, at a far lower edit quality.

\myparagraph{Quality-control trade-off.}
Scaling every \ac{lora} update by a weight $w$ at inference trades edit quality for control accuracy without retraining.
Our default $w=1$ lies near the knee of the resulting front, which dominates every baseline on \taskRepose and most baselines on the other tasks.

\myparagraph{User study.}
Since automatic metrics may not fully reflect human perception, we further conduct a two-alternative forced-choice user study (\refFig{results}, middle).
For each task we pick the two most recent task-specific baselines and one of the general baselines closest to ours in \refFig{results} (top).
In each comparison, participants see our edit and one baseline (randomized left-right) as well as the input image and condition, and answer two questions: ``Which looks more like a realistic edit while staying faithful to the source?'' (quality), and ``Which follows the target condition better?'' (control).

Our edits are preferred in 23 of the 24 comparisons, 16 of them at $p<0.01$ (binomial test). The exception is Qwen + map on \taskLoc, where we remain within the confidence interval.
Notably, some of the largest margins are against task-specific baselines trained with paired data.

\myparagraph{Fidelity.}
On Mip-NeRF 360 (\refFig{results}, bottom), our edits are the closest to the ground truth, although SEVA and DepthSplat are trained on multi-view data, and on OLATverse they are close to the best.
On RealEdit-100, ours and FLUX are the closest to the human edits.
On DeepFashion, ours trails Leffa, PCDMs, and CFLD, which are trained on its own image pairs and thus learn how its studio photos look in each pose, \eg, the silhouette and drape of the garments, which the target pose leaves open; ours never sees a DeepFashion image.
Their advantage does not come from preserving the source person (identity distance to the source, ID-Sim \cite{chaeIDSimIdentityFocusedSimilarity2026}: their $0.227$ to $0.307$, \vs our $0.167$), but partly from ground truth changing more than the pose (details in \refSec{deepfashiongt}).

\Needspace{4\baselineskip} %
\vspace{-4pt} %
\mysection{Discussion}{discussions}
\myparagraph{Dependence on judge quality.}
As the only supervision on the control axis, the judge bounds the accuracy of our method, and its biases and blind spots are inherited by the editing model.
For example, the degree-3 \ac{sh} of our relighting judge cannot supervise sharp shadows and intricate reflections.
The \ac{dmd} regularization prevents the judge from being exploited by unrealistic images, but cannot correct a judge that is wrong on realistic ones.
On the other hand, our method directly benefits from progress in perception models, as a better judge can be plugged in without new data.

\myparagraph{\nameReframe.}
Arguably, our \taskReframe model did require paired data, although indirectly through the judge. The judge is a relative pose estimator taking both the source image and edited image as inputs, and training such a relative pose estimator requires paired images of the same scene.
Nevertheless, our method remains useful here: it reaches the highest control accuracy of all methods at a higher edit quality than every task-specific baseline, and its edits are the closest to the ground-truth views of Mip-NeRF 360.
Moreover, it reuses an existing perception network instead of a dedicated data pipeline and architecture.

\myparagraph{Judges for abstract conditions.}
Beyond perception networks for well-defined quantities, \acp{vlm} can serve as judges for abstract conditions, \eg, style or mood, either via differentiable feedback \cite{kumariLearningImageEditing2026} or as rewards for reinforcement learning \cite{dirikReasonXMLLMGuidedIntrinsic2026}.

\myparagraph{Beyond image editing.}
Our formulation only requires a pre-trained conditional generator as the editing prior and a differentiable estimator of the condition as the judge, and thus extends to other domains such as video, 3D, audio, and even proteins.

\vspace{-4pt} %
\mysection{Conclusion}{conclusion}
We have presented a training paradigm that adds new control modalities to pre-trained image editing models without paired data.
A judge built on an off-the-shelf perception network supervises whether an edit satisfies the target condition, while distribution matching with the frozen editing model keeps the edit realistic and faithful to the instruction.
With the same recipe, we add trimap, lighting, pose, and camera control to the same base model, and the resulting edits are on par with or preferred over those of task-specific models trained with paired data, especially on in-the-wild images.
As perception models keep improving, we hope that adding a new control becomes as simple as finding a judge for it.

\clearpage
\section*{LLM Usage Statement}
For writing, we used an LLM to check grammar, polish sentences, and improve the flow of the text.
The logic and content of the paper came from the authors.
LLM helped with tables and figures.
For the literature review, we used the LLM to search for related work and to suggest discussions (\refSec{related}).
The authors verified every reference individually.
The idea of the method (\refSec{method}) was proposed by the authors.
For evaluation, the authors designed the evaluation plan (\refSec{experiments}), including the user study, and the LLM helped implement this plan: scaffolding the code, setting up the benchmarks, implementing the open-source baselines, and building the user study.
Finally, we used the LLM to help describe our implementation details (\refSec{implementation} and the appendix) and to ensure they are consistent with our code base.

{
    \small
    \bibliographystyle{ieeenat_fullname}
    \bibliography{main}

\begin{thebibliography}{70}
\providecommand{\natexlab}[1]{#1}
\providecommand{\url}[1]{\texttt{#1}}
\expandafter\ifx\csname urlstyle\endcsname\relax
  \providecommand{\doi}[1]{doi: #1}\else
  \providecommand{\doi}{doi: \begingroup \urlstyle{rm}\Url}\fi

\bibitem[Bai et~al.(2024)Bai, Chow, Yang, Li, Li, Zhang, and
  Yan]{baiHumanEditHighQualityHumanRewarded2024}
Jinbin Bai, Wei Chow, Ling Yang, Xiangtai Li, Juncheng Li, Hanwang Zhang, and
  Shuicheng Yan.
\newblock {{HumanEdit}}: {{A High-Quality Human-Rewarded Dataset}} for
  {{Instruction-based Image Editing}}.
\newblock \emph{arXiv preprint arXiv:2412.04280}, 2024.

\bibitem[Bansal et~al.(2024)Bansal, Chu, Schwarzschild, Sengupta, Goldblum,
  Geiping, and Goldstein]{bansalUniversalGuidanceDiffusion2024}
Arpit Bansal, Hong-Min Chu, Avi Schwarzschild, Soumyadip Sengupta, Micah
  Goldblum, Jonas Geiping, and Tom Goldstein.
\newblock Universal {{Guidance}} for {{Diffusion Models}}.
\newblock In \emph{The Twelfth International Conference on Learning
  Representations}, 2024.

\bibitem[Barron et~al.(2022)Barron, Mildenhall, Verbin, Srinivasan, and
  Hedman]{barronMipNeRF360Unbounded2022}
Jonathan~T. Barron, Ben Mildenhall, Dor Verbin, Pratul~P. Srinivasan, and Peter
  Hedman.
\newblock Mip-{{NeRF}} 360: {{Unbounded Anti-Aliased Neural Radiance Fields}}.
\newblock In \emph{Proceedings of the {{IEEE}}/{{CVF Conference}} on {{Computer
  Vision}} and {{Pattern Recognition}} ({{CVPR}})}, pages 5470--5479, 2022.

\bibitem[Bengio et~al.(2013)Bengio, L{\'e}onard, and
  Courville]{bengioEstimatingPropagatingGradients2013}
Yoshua Bengio, Nicholas L{\'e}onard, and Aaron Courville.
\newblock Estimating or {{Propagating Gradients Through Stochastic Neurons}}
  for {{Conditional Computation}}.
\newblock \emph{arXiv preprint arXiv:1308.3432}, 2013.

\bibitem[{Black Forest Labs}(2026)]{labsFLUX2KleinInteractive2026}
{Black Forest Labs}.
\newblock {{FLUX}}.2 [klein]: {{Towards Interactive Visual Intelligence}}.
\newblock
  \url{https://bfl.ai/blog/flux2-klein-towards-interactive-visual-intelligence},
  2026.

\bibitem[Cao et~al.(2021)Cao, Hidalgo, Simon, Wei, and
  Sheikh]{caoOpenPoseRealtimeMultiPerson2021}
Zhe Cao, Gines Hidalgo, Tomas Simon, Shih-En Wei, and Yaser Sheikh.
\newblock {OpenPose}: Realtime multi-person {2D} pose estimation using part
  affinity fields.
\newblock \emph{IEEE Transactions on Pattern Analysis and Machine
  Intelligence}, 43\penalty0 (1):\penalty0 172--186, 2021.

\bibitem[Carion et~al.(2026)Carion, Gustafson, Hu, Debnath, Hu, Suris, Ryali,
  Alwala, Khedr, Huang, Lei, Ma, Guo, Kalla, Marks, Greer, Wang, Sun,
  R{\"a}dle, Afouras, Mavroudi, Xu, Wu, Zhou, Momeni, Hazra, Ding, Vaze,
  Porcher, Li, Li, Kamath, Cheng, Doll{\'a}r, Ravi, Saenko, Zhang, and
  Feichtenhofer]{carionSAM3Segment2026}
Nicolas Carion, Laura Gustafson, Yuan-Ting Hu, Shoubhik Debnath, Ronghang Hu,
  Didac Suris, Chaitanya Ryali, Kalyan~Vasudev Alwala, Haitham Khedr, Andrew
  Huang, Jie Lei, Tengyu Ma, Baishan Guo, Arpit Kalla, Markus Marks, Joseph
  Greer, Meng Wang, Peize Sun, Roman R{\"a}dle, Triantafyllos Afouras,
  Effrosyni Mavroudi, Katherine Xu, Tsung-Han Wu, Yu Zhou, Liliane Momeni,
  Rishi Hazra, Shuangrui Ding, Sagar Vaze, Francois Porcher, Feng Li, Siyuan
  Li, Aishwarya Kamath, Ho~Kei Cheng, Piotr Doll{\'a}r, Nikhila Ravi, Kate
  Saenko, Pengchuan Zhang, and Christoph Feichtenhofer.
\newblock {{SAM}} 3: {{Segment Anything}} with {{Concepts}}.
\newblock In \emph{The Fourteenth International Conference on Learning
  Representations}, 2026.

\bibitem[Chae et~al.(2026)Chae, Kolkin, Wang, Zhang, Beery, and
  Ham]{chaeIDSimIdentityFocusedSimilarity2026}
Julia Chae, Nicholas Kolkin, Jui-Hsien Wang, Richard Zhang, Sara Beery, and
  Cusuh Ham.
\newblock {{ID-Sim}}: {{An Identity-Focused Similarity Metric}}.
\newblock In \emph{Proceedings of the {{IEEE}}/{{CVF Conference}} on {{Computer
  Vision}} and {{Pattern Recognition}}}, pages 11250--11262, 2026.

\bibitem[Chinchuthakun et~al.(2026)Chinchuthakun, Phongthawee, Raj, Jampani,
  Khungurn, and
  Suwajanakorn]{chinchuthakunDiffusionLightTurboAcceleratedLight2026}
Worameth Chinchuthakun, Pakkapon Phongthawee, Amit Raj, Varun Jampani, Pramook
  Khungurn, and Supasorn Suwajanakorn.
\newblock {{DiffusionLight-Turbo}}: {{Accelerated Light Probes}} for {{Free}}
  via {{Single-Pass Chrome Ball Inpainting}}.
\newblock \emph{IEEE Transactions on Pattern Analysis and Machine
  Intelligence}, 48\penalty0 (6):\penalty0 6948--6961, 2026.

\bibitem[Clark et~al.(2024)Clark, Vicol, Swersky, and
  Fleet]{clarkDirectlyFineTuningDiffusion2024}
Kevin Clark, Paul Vicol, Kevin Swersky, and David~J. Fleet.
\newblock Directly {{Fine-Tuning Diffusion Models}} on {{Differentiable
  Rewards}}.
\newblock In \emph{The Twelfth International Conference on Learning
  Representations}, 2024.

\bibitem[Deng et~al.(2009)Deng, Dong, Socher, Li, Li, and
  Fei-Fei]{dengImageNetLargescaleHierarchical2009}
Jia Deng, Wei Dong, Richard Socher, Li-Jia Li, Kai Li, and Li Fei-Fei.
\newblock {{ImageNet}}: {{A}} large-scale hierarchical image database.
\newblock In \emph{2009 {{IEEE Conference}} on {{Computer Vision}} and
  {{Pattern Recognition}}}, pages 248--255, 2009.

\bibitem[Dirik et~al.(2026)Dirik, Wang, Ceylan, Zafeiriou, and
  Fr{\"u}hst{\"u}ck]{dirikReasonXMLLMGuidedIntrinsic2026}
Alara Dirik, Tuanfeng~Yang Wang, Duygu Ceylan, Stefanos Zafeiriou, and Anna
  Fr{\"u}hst{\"u}ck.
\newblock {{ReasonX}}: {{MLLM-Guided Intrinsic Image Decomposition}}.
\newblock In \emph{Proceedings of the {{IEEE}}/{{CVF Conference}} on {{Computer
  Vision}} and {{Pattern Recognition}}}, pages 30802--30812, 2026.

\bibitem[Dong et~al.(2025)Dong, Wang, Liu, Cai, Fan, Kannala, and
  Yang]{dongReloc3rLargeScaleTraining2025}
Siyan Dong, Shuzhe Wang, Shaohui Liu, Lulu Cai, Qingnan Fan, Juho Kannala, and
  Yanchao Yang.
\newblock Reloc3r: {{Large-Scale Training}} of {{Relative Camera Pose
  Regression}} for {{Generalizable}}, {{Fast}}, and {{Accurate Visual
  Localization}}.
\newblock In \emph{Proceedings of the {{IEEE}}/{{CVF Conference}} on {{Computer
  Vision}} and {{Pattern Recognition}}}, 2025.

\bibitem[Fu et~al.(2023)Fu, Tamir, Sundaram, Chai, Zhang, Dekel, and
  Isola]{fuDreamSimLearningNew2023}
Stephanie Fu, Netanel Tamir, Shobhita Sundaram, Lucy Chai, Richard Zhang, Tali
  Dekel, and Phillip Isola.
\newblock {{DreamSim}}: {{Learning New Dimensions}} of {{Human Visual
  Similarity}} using {{Synthetic Data}}.
\newblock In \emph{Advances in {{Neural Information Processing Systems}}},
  pages 50742--50768. Curran Associates, Inc., 2023.

\bibitem[Google(2026)]{googleGemini31Flash2026}
Google.
\newblock Gemini 3.1 {{Flash Image}} ({{Nano Banana}} 2).
\newblock
  \url{https://ai.google.dev/gemini-api/docs/models/gemini-3.1-flash-image},
  2026.

\bibitem[Hu et~al.(2022)Hu, Shen, Wallis, {Allen-Zhu}, Li, Wang, Wang, and
  Chen]{huLoRALowRankAdaptation2022}
Edward~J. Hu, Yelong Shen, Phillip Wallis, Zeyuan {Allen-Zhu}, Yuanzhi Li,
  Shean Wang, Lu Wang, and Weizhu Chen.
\newblock {{LoRA}}: {{Low-Rank Adaptation}} of {{Large Language Models}}.
\newblock In \emph{The {{Tenth International Conference}} on {{Learning
  Representations}}}, 2022.

\bibitem[Ideogram(2026)]{Ideogram40}
Ideogram.
\newblock Ideogram 4.0.
\newblock \url{https://ideogram.ai/models/4.0/}, 2026.

\bibitem[Jiang et~al.(2023)Jiang, Lu, Zhang, Ma, Han, Lyu, Li, and
  Chen]{jiangRTMPoseRealTimeMultiPerson2023}
Tao Jiang, Peng Lu, Li Zhang, Ningsheng Ma, Rui Han, Chengqi Lyu, Yining Li,
  and Kai Chen.
\newblock {{RTMPose}}: {{Real-Time Multi-Person Pose Estimation}} based on
  {{MMPose}}.
\newblock \emph{arXiv preprint arXiv:2303.07399}, 2023.

\bibitem[Jin et~al.(2024)Jin, Li, Luan, Xiangli, Bi, Zhang, Xu, Sun, and
  Snavely]{jinNeuralGafferRelighting2024}
Haian Jin, Yuan Li, Fujun Luan, Yuanbo Xiangli, Sai Bi, Kai Zhang, Zexiang Xu,
  Jin Sun, and Noah Snavely.
\newblock Neural {{Gaffer}}: {{Relighting Any Object}} via {{Diffusion}}.
\newblock In \emph{Advances in {{Neural Information Processing Systems}}},
  2024.

\bibitem[Kumari et~al.(2026)Kumari, Wang, Zhao, Nitzan, Li, Singh, Zhang,
  Shechtman, Zhu, and Huang]{kumariLearningImageEditing2026}
Nupur Kumari, Sheng-Yu Wang, Nanxuan Zhao, Yotam Nitzan, Yuheng Li,
  Krishna~Kumar Singh, Richard Zhang, Eli Shechtman, Jun-Yan Zhu, and Xun
  Huang.
\newblock Learning an {{Image Editing Model}} without {{Image Editing Pairs}}.
\newblock In \emph{The {{Fourteenth International Conference}} on {{Learning
  Representations}}}, 2026.

\bibitem[Labs(2025)]{labsFLUX2FrontierVisual2025}
Black~Forest Labs.
\newblock {{FLUX}}.2: {{Frontier}} visual intelligence, 2025.

\bibitem[Labs et~al.(2025)Labs, Batifol, Blattmann, Boesel, Consul, Diagne,
  Dockhorn, English, English, Esser, Kulal, Lacey, Levi, Li, Lorenz,
  M{\"u}ller, Podell, Rombach, Saini, Sauer, and
  Smith]{labsFLUX1KontextFlow2025}
Black~Forest Labs, Stephen Batifol, Andreas Blattmann, Frederic Boesel, Saksham
  Consul, Cyril Diagne, Tim Dockhorn, Jack English, Zion English, Patrick
  Esser, Sumith Kulal, Kyle Lacey, Yam Levi, Cheng Li, Dominik Lorenz, Jonas
  M{\"u}ller, Dustin Podell, Robin Rombach, Harry Saini, Axel Sauer, and Luke
  Smith.
\newblock {{FLUX}}.1 {{Kontext}}: {{Flow Matching}} for {{In-Context Image
  Generation}} and {{Editing}} in {{Latent Space}}.
\newblock \emph{arXiv preprint arXiv:2506.15742}, 2025.

\bibitem[{leodriesch}(2025)]{OpenHDRI1K}
{leodriesch}.
\newblock Open {{HDRI 1K}}.
\newblock \url{https://huggingface.co/datasets/leodriesch/open-hdri-1k}, 2025.

\bibitem[Li et~al.(2024)Li, Yang, Kuang, Wu, Wang, Xiao, and
  Chen]{liControlNetImprovingConditional2024}
Ming Li, Taojiannan Yang, Huafeng Kuang, Jie Wu, Zhaoning Wang, Xuefeng Xiao,
  and Chen Chen.
\newblock {{ControlNet}}++: {{Improving Conditional Controls}} with {{Efficient
  Consistency Feedback}}.
\newblock In \emph{Computer Vision -- {{ECCV}} 2024}. Springer Nature
  Switzerland, 2024.

\bibitem[Li et~al.(2025)Li, Bian, Ju, Zhang, Zhuang, Shan, Zou, and
  Xu]{liBrushEditAllInOneImage2025}
Yaowei Li, Yuxuan Bian, Xuan Ju, Zhaoyang Zhang, Junhao Zhuang, Ying Shan,
  Yuexian Zou, and Qiang Xu.
\newblock {{BrushEdit}}: {{All-In-One Image Inpainting}} and {{Editing}}.
\newblock \emph{IEEE Transactions on Pattern Analysis and Machine
  Intelligence}, 2025.

\bibitem[Liang et~al.(2025)Liang, Gojcic, Ling, Munkberg, Hasselgren, Lin, Gao,
  Keller, Vijaykumar, Fidler, and Wang]{liangDiffusionRendererNeural2025}
Ruofan Liang, Zan Gojcic, Huan Ling, Jacob Munkberg, Jon Hasselgren, Chih-Hao
  Lin, Jun Gao, Alexander Keller, Nandita Vijaykumar, Sanja Fidler, and Zian
  Wang.
\newblock Diffusion {{Renderer}}: {{Neural Inverse}} and {{Forward Rendering}}
  with {{Video Diffusion Models}}.
\newblock In \emph{Proceedings of the {{IEEE}}/{{CVF Conference}} on {{Computer
  Vision}} and {{Pattern Recognition}}}, pages 26069--26080, 2025.

\bibitem[Lin et~al.(2014)Lin, Maire, Belongie, Hays, Perona, Ramanan,
  Doll{\'a}r, and Zitnick]{linMicrosoftCOCOCommon2014}
Tsung-Yi Lin, Michael Maire, Serge Belongie, James Hays, Pietro Perona, Deva
  Ramanan, Piotr Doll{\'a}r, and C.~Lawrence Zitnick.
\newblock Microsoft {{COCO}}: {{Common Objects}} in {{Context}}.
\newblock In \emph{Computer {{Vision}} -- {{ECCV}} 2014}, pages 740--755, Cham,
  2014. Springer International Publishing.

\bibitem[Liu et~al.(2025{\natexlab{a}})Liu, Gao, Liu, Du, Li, Wu, Jin, Cao,
  Zhang, Li, and Hoi]{liuDecoupledDMDCFG2025}
Dongyang Liu, Peng Gao, David Liu, Ruoyi Du, Zhen Li, Qilong Wu, Xin Jin, Sihan
  Cao, Shifeng Zhang, Hongsheng Li, and Steven Hoi.
\newblock Decoupled {{DMD}}: {{CFG Augmentation}} as the {{Spear}},
  {{Distribution Matching}} as the {{Shield}}.
\newblock \emph{arXiv preprint arXiv:2511.22677}, 2025{\natexlab{a}}.

\bibitem[Liu et~al.(2025{\natexlab{b}})Liu, Han, Xing, Yin, Wang, Cheng, Liao,
  Wang, Fu, Han, Li, Peng, Sun, Wu, Cai, Ge, Ming, Xia, Zeng, Zhu, Jiao, Zhang,
  Yu, and Jiang]{liuStep1XEditPracticalFramework2025}
Shiyu Liu, Yucheng Han, Peng Xing, Fukun Yin, Rui Wang, Wei Cheng, Jiaqi Liao,
  Yingming Wang, Honghao Fu, Chunrui Han, Guopeng Li, Yuang Peng, Quan Sun,
  Jingwei Wu, Yan Cai, Zheng Ge, Ranchen Ming, Lei Xia, Xianfang Zeng, Yibo
  Zhu, Binxing Jiao, Xiangyu Zhang, Gang Yu, and Daxin Jiang.
\newblock {{Step1X-Edit}}: {{A Practical Framework}} for {{General Image
  Editing}}.
\newblock \emph{arXiv preprint arXiv:2504.17761}, 2025{\natexlab{b}}.

\bibitem[Liu et~al.(2016)Liu, Luo, Qiu, Wang, and
  Tang]{liuDeepFashionPoweringRobust2016}
Ziwei Liu, Ping Luo, Shi Qiu, Xiaogang Wang, and Xiaoou Tang.
\newblock {{DeepFashion}}: {{Powering Robust Clothes Recognition}} and
  {{Retrieval}} with {{Rich Annotations}}.
\newblock In \emph{Proceedings of the {{IEEE Conference}} on {{Computer
  Vision}} and {{Pattern Recognition}} ({{CVPR}})}, pages 1096--1104, 2016.

\bibitem[Loper et~al.(2015)Loper, Mahmood, Romero, Pons-Moll, and
  Black]{loperSMPLSkinnedMultiperson2015}
Matthew Loper, Naureen Mahmood, Javier Romero, Gerard Pons-Moll, and Michael~J.
  Black.
\newblock {{SMPL}}: {{A Skinned Multi-Person Linear Model}}.
\newblock \emph{ACM Transactions on Graphics}, 34\penalty0 (6):\penalty0
  248:1--248:16, 2015.

\bibitem[Lu et~al.(2024)Lu, Zhang, Ma, Xie, and
  Lai]{luCoarsetoFineLatentDiffusion2024}
Yanzuo Lu, Manlin Zhang, Andy~J. Ma, Xiaohua Xie, and Jianhuang Lai.
\newblock Coarse-to-{{Fine Latent Diffusion}} for {{Pose-Guided Person Image
  Synthesis}}.
\newblock In \emph{Proceedings of the {{IEEE}}/{{CVF Conference}} on {{Computer
  Vision}} and {{Pattern Recognition}}}, pages 6420--6429, 2024.

\bibitem[Luo et~al.(2024)Luo, Darrell, Wang, Goldman, and
  Holynski]{luoReadoutGuidanceLearning2024}
Grace Luo, Trevor Darrell, Oliver Wang, Dan~B Goldman, and Aleksander Holynski.
\newblock Readout {{Guidance}}: {{Learning Control}} from {{Diffusion
  Features}}.
\newblock In \emph{Proceedings of the {{IEEE}}/{{CVF Conference}} on {{Computer
  Vision}} and {{Pattern Recognition}}}, 2024.

\bibitem[Meng et~al.(2022)Meng, He, Song, Song, Wu, Zhu, and
  Ermon]{mengSDEditGuidedImage2022}
Chenlin Meng, Yutong He, Yang Song, Jiaming Song, Jiajun Wu, Jun-Yan Zhu, and
  Stefano Ermon.
\newblock {{SDEdit}}: {{Guided Image Synthesis}} and {{Editing}} with
  {{Stochastic Differential Equations}}.
\newblock In \emph{The {{Tenth International Conference}} on {{Learning
  Representations}}}, 2022.

\bibitem[Otsu(1979)]{otsuThresholdSelectionMethod1979}
Nobuyuki Otsu.
\newblock A {{Threshold Selection Method}} from {{Gray-Level Histograms}}.
\newblock \emph{IEEE Transactions on Systems, Man, and Cybernetics}, 9\penalty0
  (1):\penalty0 62--66, 1979.

\bibitem[Prabhudesai et~al.(2023)Prabhudesai, Goyal, Pathak, and
  Fragkiadaki]{prabhudesaiAligningTexttoImageDiffusion2023}
Mihir Prabhudesai, Anirudh Goyal, Deepak Pathak, and Katerina Fragkiadaki.
\newblock Aligning {{Text-to-Image Diffusion Models}} with {{Reward
  Backpropagation}}.
\newblock \emph{arXiv preprint arXiv:2310.03739}, 2023.

\bibitem[pseudoterminalx and bghira(2024)]{PhotoConceptBucket}
pseudoterminalx and bghira.
\newblock {Photo Concept Bucket}.
\newblock \url{https://huggingface.co/datasets/bghira/photo-concept-bucket},
  2024.

\bibitem[{Qwen Team}(2026{\natexlab{a}})]{qwenQwen35NativeMultimodal2026}
{Qwen Team}.
\newblock {{Qwen3}}.5: {{Towards Native Multimodal Agents}}.
\newblock
  \url{https://www.alibabacloud.com/blog/qwen3-5-towards-native-multimodal-agents_602894},
  2026{\natexlab{a}}.

\bibitem[{Qwen Team}(2026{\natexlab{b}})]{qwenQwenImage212026}
{Qwen Team}.
\newblock Qwen-{{Image-2}}.1.
\newblock \url{https://huggingface.co/Qwen/Qwen-Image-2.1}, 2026{\natexlab{b}}.

\bibitem[S{\'a}r{\'a}ndi and Pons-Moll(2024)]{sarandiNeuralLocalizerFields2024}
Istv{\'a}n S{\'a}r{\'a}ndi and Gerard Pons-Moll.
\newblock Neural {{Localizer Fields}} for {{Continuous 3D Human Pose}} and
  {{Shape Estimation}}.
\newblock In \emph{Advances in {{Neural Information Processing Systems}}},
  2024.

\bibitem[Sartor and Peers(2025)]{sartorTeamworkCollaborativeDiffusion2025}
Sam Sartor and Pieter Peers.
\newblock Teamwork: {{Collaborative Diffusion}} with {{Low}}-rank
  {{Coordination}} and {{Adaptation}}.
\newblock In \emph{Proceedings of the {{SIGGRAPH Asia}} 2025 {{Conference
  Papers}}}, pages 1--11, 2025.

\bibitem[Sartor et~al.(2026)Sartor, Georgiev, Fischer, Deschaintre, and
  Peers]{sartorOverpaintingLocalizedContextaware2026}
Sam Sartor, Iliyan Georgiev, Michael Fischer, Valentin Deschaintre, and Pieter
  Peers.
\newblock Overpainting: {{Localized Context}}-aware {{Diffusion Image
  Editing}}.
\newblock \emph{arXiv preprint arXiv:2609.10811}, 2026.

\bibitem[Shao et~al.(2024)Shao, Wang, Zhu, Xu, Song, Bi, Zhang, Zhang, Li, Wu,
  and Guo]{shaoDeepSeekMathPushingLimits2024}
Zhihong Shao, Peiyi Wang, Qihao Zhu, Runxin Xu, Junxiao Song, Xiao Bi, Haowei
  Zhang, Mingchuan Zhang, Y.~K. Li, Y. Wu, and Daya Guo.
\newblock {{DeepSeekMath}}: {{Pushing}} the {{Limits}} of {{Mathematical
  Reasoning}} in {{Open Language Models}}.
\newblock \emph{arXiv preprint arXiv:2402.03300}, 2024.

\bibitem[Shen et~al.(2024)Shen, Ye, Zhang, Wang, Han, and
  Wei]{shenAdvancingPoseGuidedImage2024}
Fei Shen, Hu Ye, Jun Zhang, Cong Wang, Xiao Han, and Yang Wei.
\newblock Advancing {{Pose-Guided Image Synthesis}} with {{Progressive
  Conditional Diffusion Models}}.
\newblock In \emph{International {{Conference}} on {{Learning
  Representations}}}, pages 10481--10503, 2024.

\bibitem[Shi et~al.(2020)Shi, Xu, Bui, Dernoncourt, Wen, and
  Xu]{shiBenchmarkBaselineLanguageDriven2020}
Jing Shi, Ning Xu, Trung Bui, Franck Dernoncourt, Zheng Wen, and Chenliang Xu.
\newblock A {{Benchmark}} and {{Baseline}} for {{Language-Driven Image
  Editing}}.
\newblock In \emph{Proceedings of the {{Asian Conference}} on {{Computer
  Vision}}}, 2020.

\bibitem[Sim{\'e}oni et~al.(2025)Sim{\'e}oni, Vo, Seitzer, Baldassarre, Oquab,
  Jose, Khalidov, Szafraniec, Yi, Ramamonjisoa, Massa, Haziza, Wehrstedt, Wang,
  Darcet, Moutakanni, Sentana, Roberts, Vedaldi, Tolan, Brandt, Couprie,
  Mairal, J{\'e}gou, Labatut, and Bojanowski]{simeoniDINOv32025}
Oriane Sim{\'e}oni, Huy~V. Vo, Maximilian Seitzer, Federico Baldassarre, Maxime
  Oquab, Cijo Jose, Vasil Khalidov, Marc Szafraniec, Seungeun Yi, Micha{\"e}l
  Ramamonjisoa, Francisco Massa, Daniel Haziza, Luca Wehrstedt, Jianyuan Wang,
  Timoth{\'e}e Darcet, Th{\'e}o Moutakanni, Leonel Sentana, Claire Roberts,
  Andrea Vedaldi, Jamie Tolan, John Brandt, Camille Couprie, Julien Mairal,
  Herv{\'e} J{\'e}gou, Patrick Labatut, and Piotr Bojanowski.
\newblock {{DINOv3}}.
\newblock \emph{arXiv preprint arXiv:2508.10104}, 2025.

\bibitem[Song et~al.(2026)Song, Li, Ma, Tang, Wang, Zhang, Yang, Xiao, Liu,
  Zhang, Zhang, Zhang, Xu, Jiang, Han, Sun, Zhang, Huang, and
  Duan]{songJoyAIImageAwakingSpatial2026}
Lin Song, Wenbo Li, Guoqing Ma, Wei Tang, Bo Wang, Yuan Zhang, Yijun Yang,
  Yicheng Xiao, Jianhui Liu, Yanbing Zhang, Guohui Zhang, Wenhu Zhang, Hang Xu,
  Nan Jiang, Xin Han, Haoze Sun, Maoquan Zhang, Haoyang Huang, and Nan Duan.
\newblock {{JoyAI-Image}}: {{Awaking Spatial Intelligence}} in {{Unified
  Multimodal Understanding}} and {{Generation}}.
\newblock \emph{arXiv preprint arXiv:2605.04128}, 2026.

\bibitem[Sushko et~al.(2025)Sushko, Bharadwaj, Lim, Ilin, Caffee, Chen, Salehi,
  Hsieh, and Krishna]{sushkoRealEditRedditEdits2025}
Peter Sushko, Ayana Bharadwaj, Zhi~Yang Lim, Vasily Ilin, Ben Caffee, Dongping
  Chen, Mohammadreza Salehi, Cheng-Yu Hsieh, and Ranjay Krishna.
\newblock {{RealEdit}}: {{Reddit Edits As}} a {{Large-scale Empirical Dataset}}
  for {{Image Transformations}}.
\newblock In \emph{Proceedings of the {{IEEE}}/{{CVF Conference}} on {{Computer
  Vision}} and {{Pattern Recognition}}}, pages 13403--13413, 2025.

\bibitem[Tewel et~al.(2026)Tewel, Atzmon, Chechik, and
  Wolf]{tewelBootstrapYourGenerator2026}
Yoad Tewel, Yuval Atzmon, Gal Chechik, and Lior Wolf.
\newblock Bootstrap {{Your Generator}}: {{Unpaired Visual Editing}} with {{Flow
  Matching}}.
\newblock In \emph{Forty-Third {{International Conference}} on {{Machine
  Learning}}}, 2026.

\bibitem[Wang et~al.(2026)Wang, Li, Jiang, Mao, Cheng, Huang, and
  Yang]{wangRelightFormerFeedforwardGenerative2026}
Hejun Wang, Jinxi Li, Junwei Jiang, Shiwei Mao, Hu Cheng, Shouwang Huang, and
  Bo Yang.
\newblock {{RelightFormer}}: {{Feed}}-forward {{Generative Transformer}} for
  {{Multiview Object Relighting}}.
\newblock In \emph{{{SIGGRAPH Asia}} 2026 {{Conference Papers}}}. ACM, 2026.

\bibitem[Wang et~al.(2025)Wang, Chen, Karaev, Vedaldi, Rupprecht, and
  Novotny]{wangVGGTVisualGeometry2025}
Jianyuan Wang, Minghao Chen, Nikita Karaev, Andrea Vedaldi, Christian
  Rupprecht, and David Novotny.
\newblock {{VGGT}}: {{Visual Geometry Grounded Transformer}}.
\newblock In \emph{Proceedings of the {{IEEE}}/{{CVF Conference}} on {{Computer
  Vision}} and {{Pattern Recognition}}}, pages 5294--5306, 2025.

\bibitem[Wimmer et~al.(2026)Wimmer, Truong, Rakotosaona, Oechsle, Tombari,
  Schiele, and Lenssen]{wimmerAnyUpUniversalFeature2026}
Thomas Wimmer, Prune Truong, Marie-Julie Rakotosaona, Michael Oechsle, Federico
  Tombari, Bernt Schiele, and Jan~Eric Lenssen.
\newblock {{AnyUp}}: {{Universal Feature Upsampling}}.
\newblock In \emph{The Fourteenth International Conference on Learning
  Representations}, 2026.

\bibitem[Wu et~al.(2025)Wu, Li, Zhou, Lin, Gao, Yan, Yin, Bai, Xu, Chen, Chen,
  Tang, Zhang, Wang, Yang, Yu, Cheng, Liu, Li, Zhang, Meng, Wei, Ni, Chen, Cao,
  Peng, Qu, Wu, Wang, Yu, Wen, Feng, Xu, Wang, Zhang, Zhu, Wu, Cai, and
  Liu]{wuQwenImageTechnicalReport2025}
Chenfei Wu, Jiahao Li, Jingren Zhou, Junyang Lin, Kaiyuan Gao, Kun Yan,
  Sheng-ming Yin, Shuai Bai, Xiao Xu, Yilei Chen, Yuxiang Chen, Zecheng Tang,
  Zekai Zhang, Zhengyi Wang, An Yang, Bowen Yu, Chen Cheng, Dayiheng Liu,
  Deqing Li, Hang Zhang, Hao Meng, Hu Wei, Jingyuan Ni, Kai Chen, Kuan Cao,
  Liang Peng, Lin Qu, Minggang Wu, Peng Wang, Shuting Yu, Tingkun Wen, Wensen
  Feng, Xiaoxiao Xu, Yi Wang, Yichang Zhang, Yongqiang Zhu, Yujia Wu, Yuxuan
  Cai, and Zenan Liu.
\newblock Qwen-{{Image Technical Report}}.
\newblock \emph{arXiv preprint arXiv:2508.02324}, 2025.

\bibitem[Wu et~al.(2026)Wu, Jiang, Ku, Nie, Liu, and
  Chen]{wuEditRewardHumanAlignedReward2026}
Keming Wu, Sicong Jiang, Max Ku, Ping Nie, Minghao Liu, and Wenhu Chen.
\newblock {{EditReward}}: {{A Human-Aligned Reward Model}} for
  {{Instruction-Guided Image Editing}}.
\newblock In \emph{The {{Fourteenth International Conference}} on {{Learning
  Representations}}}, pages 46591--46622, 2026.

\bibitem[Xu et~al.(2025)Xu, Peng, Wang, Blum, Barath, Geiger, and
  Pollefeys]{xuDepthSplatConnectingGaussian2025}
Haofei Xu, Songyou Peng, Fangjinhua Wang, Hermann Blum, Daniel Barath, Andreas
  Geiger, and Marc Pollefeys.
\newblock {{DepthSplat}}: {{Connecting Gaussian Splatting}} and {{Depth}}.
\newblock In \emph{Proceedings of the {{IEEE}}/{{CVF Conference}} on {{Computer
  Vision}} and {{Pattern Recognition}}}, pages 16453--16463, 2025.

\bibitem[Xu et~al.(2023)Xu, Liu, Wu, Tong, Li, Ding, Tang, and
  Dong]{xuImageRewardLearningEvaluating2023}
Jiazheng Xu, Xiao Liu, Yuchen Wu, Yuxuan Tong, Qinkai Li, Ming Ding, Jie Tang,
  and Yuxiao Dong.
\newblock {{ImageReward}}: {{Learning}} and {{Evaluating Human Preferences}}
  for {{Text-to-Image Generation}}.
\newblock In \emph{Advances in Neural Information Processing Systems}, 2023.

\bibitem[Xu et~al.(2022)Xu, Zhang, Zhang, and Tao]{xuViTPoseSimpleVision2022}
Yufei Xu, Jing Zhang, Qiming Zhang, and Dacheng Tao.
\newblock {{ViTPose}}: {{Simple Vision Transformer Baselines}} for {{Human Pose
  Estimation}}.
\newblock In \emph{Advances in {{Neural Information Processing Systems}}},
  pages 38571--38584. Curran Associates, Inc., 2022.

\bibitem[Xu et~al.(2026)Xu, Duan, Ji, Zhang, Liu, Min, Gu, Zhang, Xu, Chen, Li,
  and Zhai]{xuEditHF1MMillionScaleRich2026}
Zitong Xu, Huiyu Duan, Zhongpeng Ji, Xinyun Zhang, Yutao Liu, Xiongkuo Min, Ke
  Gu, Jian Zhang, Shusong Xu, Jinwei Chen, Bo Li, and Guangtao Zhai.
\newblock {{EditHF-1M}}: {{A Million-Scale Rich Human Preference Feedback}} for
  {{Image Editing}}.
\newblock \emph{arXiv preprint arXiv:2603.14916}, 2026.

\bibitem[Yin et~al.(2024{\natexlab{a}})Yin, Gharbi, Park, Zhang, Shechtman,
  Durand, and Freeman]{yinImprovedDistributionMatching2024}
Tianwei Yin, Micha{\"e}l Gharbi, Taesung Park, Richard Zhang, Eli Shechtman,
  Fr{\'e}do Durand, and William~T. Freeman.
\newblock Improved {{Distribution Matching Distillation}} for {{Fast Image
  Synthesis}}.
\newblock In \emph{Advances in {{Neural Information Processing Systems}}},
  pages 47455--47487. Curran Associates, Inc., 2024{\natexlab{a}}.

\bibitem[Yin et~al.(2024{\natexlab{b}})Yin, Gharbi, Zhang, Shechtman, Durand,
  Freeman, and Park]{yinOneStepDiffusionDistribution2024}
Tianwei Yin, Micha{\"e}l Gharbi, Richard Zhang, Eli Shechtman, Fr{\'e}do
  Durand, William~T. Freeman, and Taesung Park.
\newblock One-{{Step Diffusion}} with {{Distribution Matching Distillation}}.
\newblock In \emph{2024 {{IEEE}}/{{CVF Conference}} on {{Computer Vision}} and
  {{Pattern Recognition}} ({{CVPR}})}, pages 6613--6623, 2024{\natexlab{b}}.

\bibitem[Yu et~al.(2023)Yu, Wang, Zhao, Ghanem, and
  Zhang]{yuFreeDoMTrainingFreeEnergyGuided2023}
Jiwen Yu, Yinhuai Wang, Chen Zhao, Bernard Ghanem, and Jian Zhang.
\newblock {{FreeDoM}}: {{Training-Free Energy-Guided Conditional Diffusion
  Model}}.
\newblock In \emph{Proceedings of the {{IEEE}}/{{CVF International Conference}}
  on {{Computer Vision}}}, 2023.

\bibitem[Zhang et~al.(2023)Zhang, Mo, Chen, Sun, and
  Su]{zhangMagicBrushManuallyAnnotated2023}
Kai Zhang, Lingbo Mo, Wenhu Chen, Huan Sun, and Yu Su.
\newblock {{MagicBrush}}: {{A Manually Annotated Dataset}} for
  {{Instruction-Guided Image Editing}}.
\newblock In \emph{Advances in {{Neural Information Processing Systems}}},
  2023.

\bibitem[Zhang et~al.(2025{\natexlab{a}})Zhang, Rao, and
  Agrawala]{zhangScalingIntheWildTraining2025}
Lvmin Zhang, Anyi Rao, and Maneesh Agrawala.
\newblock Scaling {{In}}-the-{{Wild Training}} for {{Diffusion}}-based
  {{Illumination Harmonization}} and {{Editing}} by {{Imposing Consistent Light
  Transport}}.
\newblock In \emph{The {{Thirteenth International Conference}} on {{Learning
  Representations}}}, 2025{\natexlab{a}}.

\bibitem[Zhang et~al.(2018)Zhang, Isola, Efros, Shechtman, and
  Wang]{zhangUnreasonableEffectivenessDeep2018}
Richard Zhang, Phillip Isola, Alexei~A. Efros, Eli Shechtman, and Oliver Wang.
\newblock The {{Unreasonable Effectiveness}} of {{Deep Features}} as a
  {{Perceptual Metric}}.
\newblock In \emph{Proceedings of the {{IEEE Conference}} on {{Computer
  Vision}} and {{Pattern Recognition}}}, pages 586--595, 2018.

\bibitem[Zhang et~al.(2025{\natexlab{b}})Zhang, Georgiev, Fischer,
  {Hold-Geoffroy}, Lalonde, and
  Deschaintre]{zhangUniLightUnifiedRepresentation2025}
Zitian Zhang, Iliyan Georgiev, Michael Fischer, Yannick {Hold-Geoffroy},
  Jean-Fran{\c c}ois Lalonde, and Valentin Deschaintre.
\newblock {{UniLight}}: {{A Unified Representation}} for {{Lighting}}.
\newblock \emph{arXiv preprint arXiv:2512.04267}, 2025{\natexlab{b}}.

\bibitem[Zhao et~al.(2026)Zhao, Wu, Li, Meng, Li, Zhang, Zhou, Lin, Gao, Cao,
  Yan, Peng, Jiang, Li, Tang, Yin, Wu, Xu, Chen, Wang, Shu, Zhang, Wang, Chen,
  Ba, Xu, Wu, Chen, Tang, Zhang, Wang, Liu, Zhou, Yang, Cheng, Lv, Liu, Zhou,
  Xiong, Shi, Wei, Zhao, Liu, Zhang, Zhang, Chen, He, Xue, Qu, Tang, Feng, Wu,
  Sun, Ni, Men, Bai, Zheng, Lan, Zhang, Wen, Wang, Qiao, Lu, Zhou, Deng, Xu,
  Fang, Chen, Wang, Fan, Zhang, Xu, Wu, Ma, and
  Cai]{zhaoQwenImage20TechnicalReport2026}
Bing Zhao, Chenfei Wu, Deqing Li, Hao Meng, Jiahao Li, Jie Zhang, Jingren Zhou,
  Junyang Lin, Kaiyuan Gao, Kuan Cao, Kun Yan, Liang Peng, Lihan Jiang,
  Niantong Li, Ningyuan Tang, Shengming Yin, Tianhe Wu, Xiao Xu, Xiaoyue Chen,
  Xihua Wang, Yan Shu, Yanran Zhang, Yi Wang, Yilei Chen, Ying Ba, Yixian Xu,
  Yujia Wu, Yuxiang Chen, Zecheng Tang, Zekai Zhang, Zhendong Wang, Zihao Liu,
  Zikai Zhou, An Yang, Chen Cheng, Chenxu Lv, Dayiheng Liu, Fan Zhou, Hantian
  Xiong, Hongzhu Shi, Hu Wei, Huihong Zhao, Ivy Liu, Jianwei Zhang, Jiawei
  Zhang, Kai Chen, Kang He, Levon Xue, Lin Qu, Linhan Tang, Luwen Feng,
  Minggang Wu, Minmin Sun, Na Ni, Rui Men, Shuai Bai, Sishou Zheng, Tao Lan,
  Tianqi Zhang, Tingkun Wen, Wei Wang, Weixu Qiao, Weiyi Lu, Wenmeng Zhou,
  Xiaodong Deng, Xiaoxiao Xu, Xinlei Fang, Xionghui Chen, Yanan Wang, Yang Fan,
  Yichang Zhang, Yixuan Xu, Yu Wu, Zhiyuan Ma, and Zhizhi Cai.
\newblock Qwen-{{Image-2}}.0 {{Technical Report}}.
\newblock \emph{arXiv preprint arXiv:2605.10730}, 2026.

\bibitem[Zheng et~al.(2024)Zheng, Gao, Fan, Liu, Laaksonen, Ouyang, and
  Sebe]{zhengBilateralReferenceHighResolution2024}
Peng Zheng, Dehong Gao, Deng-Ping Fan, Li Liu, Jorma Laaksonen, Wanli Ouyang,
  and Nicu Sebe.
\newblock Bilateral {{Reference}} for {{High-Resolution Dichotomous Image
  Segmentation}}.
\newblock \emph{CAAI Artificial Intelligence Research}, 3:\penalty0 9150038,
  2024.

\bibitem[Zhou et~al.(2025{\natexlab{a}})Zhou, Gao, Voleti, Vasishta, Yao, Boss,
  Torr, Rupprecht, and Jampani]{zhouStableVirtualCamera2025}
Jensen Zhou, Hang Gao, Vikram Voleti, Aaryaman Vasishta, Chun-Han Yao, Mark
  Boss, Philip Torr, Christian Rupprecht, and Varun Jampani.
\newblock Stable {{Virtual Camera}}: {{Generative View Synthesis}} with
  {{Diffusion Models}}.
\newblock In \emph{Proceedings of the {{IEEE}}/{{CVF International Conference}}
  on {{Computer Vision}}}, pages 12405--12414, 2025{\natexlab{a}}.

\bibitem[Zhou et~al.(2025{\natexlab{b}})Zhou, Chen, Rao, Teufel, Lyu, Minasian,
  Sotnychenko, Long, Habermann, and
  Theobalt]{zhouOLATverseLargescaleRealworld2025}
Xilong Zhou, Jianchun Chen, Pramod Rao, Timo Teufel, Linjie Lyu, Tigran
  Minasian, Oleksandr Sotnychenko, Xiao-Xiao Long, Marc Habermann, and
  Christian Theobalt.
\newblock {{OLATverse}}: {{A Large-scale Real-world Object Dataset}} with
  {{Precise Lighting Control}}.
\newblock \emph{arXiv preprint arXiv:2511.02483}, 2025{\natexlab{b}}.

\bibitem[Zhou et~al.(2025{\natexlab{c}})Zhou, Liu, Han, Liu, Ng, Xie, Cong, Li,
  Xu, {Perez-Rua}, Patel, Xiang, Shi, and He]{zhouLearningFlowFields2025}
Zijian Zhou, Shikun Liu, Xiao Han, Haozhe Liu, Kam~Woh Ng, Tian Xie, Yuren
  Cong, Hang Li, Mengmeng Xu, Juan-Manuel {Perez-Rua}, Aditya Patel, Tao Xiang,
  Miaojing Shi, and Sen He.
\newblock Learning {{Flow Fields}} in {{Attention}} for {{Controllable Person
  Image Generation}}.
\newblock In \emph{Proceedings of the {{IEEE}}/{{CVF Conference}} on {{Computer
  Vision}} and {{Pattern Recognition}}}, pages 2491--2501, 2025{\natexlab{c}}.

\end{thebibliography}
}

\clearpage
\appendix
\renewcommand{\contentsname}{Appendix}

\addtocontents{toc}{\protect\setcounter{tocdepth}{2}}
{\small\makeatletter
  \renewcommand*\l@section{\@dottedtocline{1}{0em}{1.8em}}%
  \renewcommand*\l@subsection{\@dottedtocline{2}{1.8em}{2.2em}}%
  \def\numberline#1#2.~{\hb@xt@\@tempdima{#1.\hfil}}%
  \makeatother
  \tableofcontents}

\mysection{Judge Details}{judgedetails}
We give the judge loss \lossJudge of each task in the notation of \refSec{judge}.

\myparagraph{\nameLocSpaced.}
We denote the white pixels of the trimap by $\Omega_1$ (must change), the black ones by $\Omega_0$ (must be preserved), and the gray ones by $\Omega_{1/2}$ (may change).
Denoting by $\perception(\image)_x$ the feature at pixel $x$ from the 11th of the 12 blocks of DINOv3 ViT-S/16 \cite{simeoniDINOv32025}, upsampled to the image resolution with AnyUp \cite{wimmerAnyUpUniversalFeature2026}, we compute a change map
\begin{equation}
  \boldsymbol{D}_x = \mathcal{N}\big(1 - \cos(\perception(\imageSource)_x, \perception(\imageEdited)_x)\big),
  \label{eq:changemap}
\end{equation}
where $\mathcal{N}$ normalizes the map per image to $[0, 1]$ by its 1st and 99th percentiles and binarizes it at its Otsu threshold \cite{otsuThresholdSelectionMethod1979} with a straight-through gradient estimator \cite{bengioEstimatingPropagatingGradients2013}.
We skip the last block because its features share an image-global component, so that a local edit also moves those of distant, unedited patches, whereas the features of the 11th block localize the change more sharply.

The judge loss enforces change in $\Omega_1$ and preservation in $\Omega_0$, and leaves $\Omega_{1/2}$ unconstrained:
\begin{equation}
  \lossJudge = \frac{\lambda_\text{change}}{|\Omega_1|} \sum_{x \in \Omega_1} (1 - \boldsymbol{D}_x)
  + \frac{\lambda_\text{keep}}{|\Omega_0|} \sum_{x \in \Omega_0} \big|\imageEdited(x) - \imageSource(x)\big|,
  \label{eq:localizing}
\end{equation}
where $|\cdot|$ is the mean absolute RGB difference in $[0, 1]$, the area normalization makes small and large regions weigh equally, $\lambda_\text{change} = 2$, and $\lambda_\text{keep} = 10$.

\myparagraph{\nameRelight.}
A head of UniLight \cite{zhangUniLightUnifiedRepresentation2025} predicts the degree-3 \ac{sh} coefficients $\perception(\imageEdited) \in \mathbb{R}^{3 \times 16}$.
We denote by $\boldsymbol{S}$ the target coefficients, obtained by projecting the target \ac{envmap} \condition into the same \ac{sh} basis after capping each pixel's largest channel at $1000$ (with its hue preserved), so that a sun does not dominate the low-order coefficients.
Because the absolute brightness of an edit is under-determined, we separate the lighting direction from its intensity:
\begin{equation}
  \begin{aligned}
    \lossJudge = {} & 1 - \cos\big(\perception(\imageEdited), \boldsymbol{S}\big) \\
    & + \frac{\lambda_\text{int}}{3} \big\| \log\big(1 + \perception(\imageEdited)^{0}\big) - \log\big(1 + \boldsymbol{S}^{0}\big) \big\|_2^2,
  \end{aligned}
  \label{eq:relighting}
\end{equation}
where the cosine similarity is computed over the flattened coefficients, the superscript $0$ denotes the DC coefficients of the three color channels, which are proportional to the mean radiance, negative DC coefficients are clamped to zero, and $\lambda_\text{int} = 0.1$.

\myparagraph{\nameRepose.}
ViTPose \cite{xuViTPoseSimpleVision2022} predicts the 17 COCO keypoints, \ie, the OpenPose \cite{caoOpenPoseRealtimeMultiPerson2021} keypoints without the neck, so we denote by $\boldsymbol{K}$ these 17 keypoints of the sampled target pose.
We decode the predicted heatmaps into keypoints $\perception(\imageEdited)_k$ with a differentiable spatial soft-argmax with temperature $0.02$ and compute a confidence-weighted mean squared error over the keypoints and their two coordinates
\begin{equation}
  \lossJudge = \frac{\sum_{k} w_k \big\| \perception(\imageEdited)_k - \boldsymbol{K}_k \big\|_2^2}{2 \sum_{k} w_k},
  \label{eq:reposing}
\end{equation}
where the sum runs over the target keypoints inside the frame, and the weights $w_k$ are a softmax over them of the judge's confidence $c_k \in [0, 1]$, \ie, its heatmap maximum, with temperature $0.25$.
ViTPose-B sees a bilinearly resampled $192 \times 256$ crop around the target and source keypoints, padded by $25\%$, so that gradients reach the edited pixels.
The crop box and the weights $w_k$ are detached, so that the model can lower the loss neither by shifting the crop nor by making the judge less confident on wrong keypoints.

\myparagraph{\nameReframe.}
We express the target relative camera pose as $\condition = (\boldsymbol{R}, \boldsymbol{t})$ and the estimate of Reloc3r \cite{dongReloc3rLargeScaleTraining2025} as $(\boldsymbol{\hat{R}}, \boldsymbol{\hat{t}})$.
As the relative pose from two images is only defined up to scale, we follow the training objective of Reloc3r and penalize the geodesic rotation error and the angle between the translation directions:
\begin{equation}
  \lossJudge = \arccos\frac{\operatorname{tr}(\hat{\boldsymbol{R}}^\top \boldsymbol{R}) - 1}{2}
  + \arccos\frac{\hat{\boldsymbol{t}}^\top \boldsymbol{t}}{\|\hat{\boldsymbol{t}}\| \, \|\boldsymbol{t}\|},
  \label{eq:reframing}
\end{equation}
where $\operatorname{tr}$ is the trace and both terms are angles in radians.
The judge is thus blind to the length of $\boldsymbol{t}$, and so is our control metric; the distance change of the target camera is not supervised, which is why we keep it small in training (a factor of $0.85$ to $1.15$, \refSec{trainingdata}).

\mysection{Additional Implementation Details}{implementationdetails}
The long-form versions of the abbreviated text instructions in \refTab{tasks} are:

\begin{itemize}
    \item \textbf{\nameRelight}: \prompt{Change the lighting of this image with the original scene and materials preserved faithfully.}
    \item \textbf{\nameRepose}: \prompt{Change realistically only the pose of the person, with everything else faithfully preserved.}
    \item \textbf{\nameReframe}: \prompt{Re-view this image from a different but plausible camera angle, preserving the exact identity, geometry, materials, and spatial layout of all objects and the scene; only the viewpoint changes.}
\end{itemize}
The judge weight \lambdaJudge of \refEq{total} is $1$ for \taskLoc, $0.3$ for \taskRelight, $200$ for \taskRepose, and $1$ for \taskReframe.

\myparagraph{Base models.}
\ourInit stands for the FLUX.2 Klein family \cite{labsFLUX2KleinInteractive2026}, of which we use two checkpoints, the same for all four tasks.
The editing model \ourModel and the auxiliary model $\editingModel_\phi$ start from the step-distilled FLUX.2 [klein] 4B, which samples in $\numSteps=4$ steps without guidance.
The real score $\hat{\image}_\text{real}$ in \refEq{dmd_grad} instead comes from the undistilled FLUX.2 [klein] Base 9B, with classifier-free guidance of scale $4$ which we found necessary, as also reported by Decoupled DMD \cite{liuDecoupledDMDCFG2025}.
All checkpoints share the FLUX.2 VAE latent space.

\myparagraph{Training.}
Each task is trained on 8 GPUs with one source image per GPU, \ie, an effective batch of 8, until convergence: 10K (\taskLoc), 20K (\taskRelight), 10K (\taskRepose), and 40K (\taskReframe) steps, which take 3.7, 7.1, 3.5, and 17.3 hours, respectively, on 8 NVIDIA H100 GPUs.
Both \acp{lora} are trained with AdamW at a learning rate of $2 \times 10^{-5}$ and gradients clipped to norm $1$, and a weight decay of $0.01$, \ourModel with $\beta_1 = 0.9$ and $\beta_2 = 0.999$, and $\editingModel_\phi$ with $\beta_1 = 0$ and $\beta_2 = 0.9$, with 5 updates of $\editingModel_\phi$ per update of \ourModel.

\begin{algorithm}[t]
  \small
  \caption{One training iteration. Images enter the networks as FLUX.2 VAE latents, and the VAE decoder $\mathcal{D}$ decodes the edit for the judge; $\boldsymbol{v}$ is the velocity a network predicts and $\operatorname{sg}$ the stop-gradient.}
  \label{alg:dmd}
  \begin{algorithmic}[1]
    \Require \imageSource, \instruction, \condition; timesteps $t_1 > \dots > t_\numSteps$
    \Statex \textit{DMD2 backward simulation}
    \Function{Sample}{$\imageSource, \instruction, \condition$}
      \State $k \sim \mathcal{U}\{1, \dots, \numSteps\}$, \ $\boldsymbol{z} \sim \mathcal{N}(\boldsymbol{0}, \boldsymbol{I})$
      \For{$j = 1, \dots, k-1$}
        \State $\hat{\image} \gets \operatorname{sg}\big(\boldsymbol{z} - t_j \, \boldsymbol{v}_\parameters(\boldsymbol{z}, t_j; \imageSource, \instruction, \condition)\big)$
        \State $\boldsymbol{z} \gets (1 - t_{j+1}) \, \hat{\image} + t_{j+1} \boldsymbol{\epsilon}$, \ $\boldsymbol{\epsilon} \sim \mathcal{N}(\boldsymbol{0}, \boldsymbol{I})$
      \EndFor
      \State \Return $\boldsymbol{z} - t_k \, \boldsymbol{v}_\parameters(\boldsymbol{z}, t_k; \imageSource, \instruction, \condition)$
    \EndFunction
    \Statex \textit{Fake score update}
    \State $\image' \gets \operatorname{sg}\big(\Call{Sample}{\imageSource, \instruction, \condition}\big)$
    \For{5 times}
      \State $t \sim p(t)$, \ $\boldsymbol{\epsilon} \sim \mathcal{N}(\boldsymbol{0}, \boldsymbol{I})$, \ $\boldsymbol{z}_t \gets (1 - t) \, \image' + t \boldsymbol{\epsilon}$
      \State $\phi \gets \textsc{AdamW}\big(\phi, \nabla_\phi \|\boldsymbol{v}_\phi(\boldsymbol{z}_t, t; \imageSource, \instruction) - (\boldsymbol{\epsilon} - \image')\|^2\big)$
    \EndFor
    \Statex \textit{Editing model update}
    \State $\imageEdited \gets \Call{Sample}{\imageSource, \instruction, \condition}$
    \State $t \sim p(t)$, \ $\boldsymbol{\epsilon} \sim \mathcal{N}(\boldsymbol{0}, \boldsymbol{I})$, \ $\image_e^t \gets (1 - t) \operatorname{sg}(\imageEdited) + t \boldsymbol{\epsilon}$
    \State $\hat{\image}_\text{fake} \gets \image_e^t - t \, \boldsymbol{v}_\phi(\image_e^t, t; \imageSource, \instruction)$
    \State $\hat{\image}_{\instruction} \gets \image_e^t - t \, \boldsymbol{v}_\text{real}(\image_e^t, t; \imageSource, \instruction)$
    \State $\hat{\image}_{\varnothing} \gets \image_e^t - t \, \boldsymbol{v}_\text{real}(\image_e^t, t; \imageSource, \varnothing)$ \Comment{empty prompt}
    \State $\hat{\image}_\text{real} \gets \hat{\image}_{\varnothing} + 4 \, (\hat{\image}_{\instruction} - \hat{\image}_{\varnothing})$
    \State $\boldsymbol{g} \gets (\hat{\image}_\text{fake} - \hat{\image}_\text{real}) \,/\, \|\imageEdited - \hat{\image}_\text{real}\|_1$
    \State $\lossDMD \gets \frac{1}{2} \big\| \imageEdited - \operatorname{sg}(\imageEdited - \boldsymbol{g}) \big\|^2$ \Comment{$\nabla_{\imageEdited} \lossDMD = \boldsymbol{g}$}
    \State $\lossJudge \gets \judge\big(\imageSource, \mathcal{D}(\imageEdited), \condition\big)$
    \State $\parameters \gets \textsc{AdamW}\big(\parameters, \nabla_\parameters (\lambdaJudge \lossJudge + \lossDMD)\big)$
  \end{algorithmic}
\end{algorithm}

\myparagraph{Algorithm.}
\refAlg{dmd} details the optimization of \refEq{dmd_grad}.
\textsc{Sample} is the backward simulation of DMD2 \cite{yinImprovedDistributionMatching2024}, which re-noises with fresh noise between steps, whereas inference runs the deterministic Euler sampler of FLUX.
The timesteps $t_k$ and the distribution $p(t)$ both warp uniform values by the timestep shift of FLUX: $t_k$ warps the $\numSteps = 4$ evenly spaced values from $1$ to $1/\numSteps$, and $p(t)$ warps a continuous uniform distribution, which thus favors high noise levels.
The weight $w_t$ of \refEq{dmd_grad} is the per-sample normalization of DMD2, the inverse $\ell_1$ distance between \imageEdited and $\hat{\image}_\text{real}$.

\myparagraph{Top padding for \taskRelight.}
Our \taskRelight model learns a shortcut due to the judge limitation: it brightens a thin band along the top edge of the generated image, which UniLight reads as light from above.
Since the band is tied to the frame rather than the scene, at inference we reflect-pad the source by 32 rows (two token rows) at the top, with negative row position ids so that the original rows keep theirs, and drop these rows from the edit; training never pads.
Both \taskRelight test sets are evaluated this way.

\mysection{Data Details}{datadetails}
\mysubsection{Training Data}{trainingdata}
All tasks are trained at a resolution of $512 \times 512$, and all splits below are 80/10/10 into training, validation, and test sets.
All hyperparameters are chosen on the validation split.

\myparagraph{Photo Concept Bucket.}
\taskLoc and \taskRelight are trained on Photo Concept Bucket \cite{PhotoConceptBucket}, a collection of captioned stock photos.
We keep the photos with a short side of at least 1024 pixels, an aspect ratio between 0.4 and 2.5, and a non-empty caption, center-crop each to a square, and split the resulting ${\sim}$10K photos so that all \taskLoc instructions and trimaps generated on a photo fall into the same split.
For \taskLoc, we generate instruction--trimap pairs offline on these photos, as detailed next.
For \taskRelight, the target \acp{envmap} come from Open HDRI 1K \cite{OpenHDRI1K}, 3{,}491 real HDR panoramas pooled from public HDRI libraries, which we split in the same way, so that the test lighting is unseen during training.

\myparagraph{\nameLocSpaced{} data.}
\begin{table}[t]
  \centering
  \small
  \caption{Trimap rules of \taskLoc for each region kind and edit category. $P$ is the region, $H$ its halo, and $K$ its piece; each rule lists the white and gray pixels, and all others are black. -- marks not applicable.}
  \label{tab:trimap_rules}
  \begin{tabular}{@{}lll@{}}
    \toprule
    Rule & White & Gray \\
    \midrule
    full & $P$ & -- \\
    halo & $P$ & $H \setminus P$ \\
    piece & $K$ & $P \setminus K$ \\
    some & -- & $P$ \\
    piece-some & -- & $K$ \\
    \bottomrule
  \end{tabular}

  \medskip
  \setlength{\tabcolsep}{4pt}
  \footnotesize
  \begin{tabular}{@{}llll@{}}
    \toprule
    & Instance & Area & Background \\
    \midrule
    Add & -- & some, piece-some & some, piece-some \\
    Remove & full, halo & -- & -- \\
    Replace & halo & -- & -- \\
    Appearance & full, halo, piece & -- & -- \\
    Coating & full, halo, piece & full, halo, piece & -- \\
    Background & -- & -- & some \\
    \bottomrule
  \end{tabular}
\end{table}
As described in \refSec{judge}, we draw the region first and let a \ac{vlm}, Qwen3.5-27B \cite{qwenQwen35NativeMultimodal2026}, write an instruction that fits it, in three stages.

(1) Regions. The \ac{vlm} lists the visible things and stuff in the photo, and SAM~3 \cite{carionSAM3Segment2026} segments each named noun.
From these segments, we take three kinds of region $P$ per photo: three \emph{instances} (one thing), two \emph{areas} (the segments of one stuff noun minus every thing on them, \eg, a wall without its paintings), and the \emph{background} (everything but the things).
Two operations derive further masks from $P$ to mimic how a user would draw it: the \emph{halo} $H$, a loose trace around $P$ given by its convex hull grown with a wobbly edge, and the \emph{piece} $K$, the intersection of $P$ with a hand-drawn shape covering 35\% to 85\% of $P$.
Masks whose area is out of range or that are too fragmented are resampled.

(2) Instructions. Each region is assigned an edit category, from adding, removing, or replacing an object, altering its appearance (color, material, or pattern), coating it (\eg, with snow or rust), and changing the background.
The \ac{vlm} sees $P$ as a tinted overlay on the photo and as a zoomed crop, with its size, kind, and noun, and writes an instruction that states only the change, without location words, \eg, ``Add a bowl of apples.''
Each prompt shows five random examples from a pool of about 40 per category; proposals that name the noun or use location words are rejected, and removals are templated as ``Remove the $\langle$noun$\rangle$.''

(3) Trimaps. The region kind and edit category then decide one or more trimap rules (\refTab{trimap_rules}), and a training sample draws one of them uniformly.
An area covering more than 90\% of the frame only gets the piece rules, since the others would be whole-image edits.
This yields 64{,}975 instructions with 133{,}569 trimaps on 9{,}919 photos.

\myparagraph{COCO.}
For \taskRepose, we build a pool of real photos from the person keypoint annotations of COCO \cite{linMicrosoftCOCOCommon2014}.
From each image, we keep at most one person whose person-centered square crop shows at least 10 of the 17 annotated keypoints, is spanned by the person over at least half of its width or height, and overlaps no other person by more than $2\%$ of its area.
This yields 18{,}712 crops, split by image.

Since a pose taken verbatim from another photo mostly asks to move or resize the person, we instead precompute realizable target poses: we fit SMPL \cite{loperSMPLSkinnedMultiperson2015} to each crop with NLF \cite{sarandiNeuralLocalizerFields2024} and interpolate its body joints toward the pose of another person from the same split while keeping the source's body shape, global orientation, and position.
The interpolation acts on a random body part (the full body, the upper body, both arms, one arm, or the legs) with a weight drawn from $[0.4, 1]$, and a target is kept only if its keypoints move by $0.1$ to $0.6$ torso lengths on average and at least 8 of them stay in the frame; we store 16 targets per crop and draw one of them each time the crop is loaded.
We also randomly rotate the skeleton about its vertical (gravity) axis.

Since SMPL joints are not COCO keypoints, \eg, at the hips, we regress each of the 17 COCO keypoints as a non-negative, sum-to-one combination of the 100 SMPL vertices and joints nearest to its SMPL counterpart, with weights fit to the COCO annotations of training crops, and project them with the camera of the NLF fit, a pinhole with a $55^\circ$ field of view over the long side of the original photo.
The 18th OpenPose keypoint, the neck, is the midpoint of the two shoulders and is dropped when either shoulder is missing.
Keypoints that leave the frame are neither drawn in the condition map nor scored by the judge.

\myparagraph{ImageNet-1K.}
For \taskReframe, whose condition needs no annotation, we train on ImageNet-1K \cite{dengImageNetLargescaleHierarchical2009}, resized and center-cropped to a square, and split by image.
The source camera sits on the equator of a sphere of radius 3 around the scene center and looks at it with a $50^\circ$ vertical field of view.
The target camera is moved on this sphere by an azimuth offset whose magnitude is drawn uniformly from $[0^\circ, 45^\circ]$ with probability $0.7$ and from $[45^\circ, 90^\circ]$ otherwise, with a random sign, and by an elevation offset drawn uniformly from $[-15^\circ, 30^\circ]$; its distance to the center is scaled by a factor drawn uniformly from $[0.85, 1.15]$.
Over training, the azimuth range grows linearly from $45^\circ$ to $90^\circ$ between steps 2K and 12K.
For the last 18K of the 40K training steps, the target camera is additionally turned away from the center by a yaw, pitch, and roll each drawn uniformly from $[-12^\circ, 12^\circ]$.
In the Plücker ray map, the moments are divided by the orbit radius.

\mysubsection{Test Data}{testdata}
Our in-the-wild sets take their source images from the held-out test splits above and draw each target condition once with a fixed seed from the sampler used in training (except for \taskReframe, see below), so that all methods are evaluated on identical cases:
1K cases on Photo Concept Bucket photos for \taskLoc;
1K Photo Concept Bucket photos, each under a held-out \ac{envmap}, for \taskRelight;
1K COCO crops for \taskRepose;
and 100 Photo Concept Bucket photos for \taskReframe, each with the same 10 target cameras, taken from the figure-eight (lemniscate) trajectory of SEVA \cite{zhouStableVirtualCamera2025} around the source camera.
The established benchmarks are the 180 test cases of Overpainting \cite{sartorOverpaintingLocalizedContextaware2026} (OP-180) for \taskLoc, which provide trimaps but no ground-truth edits, so its image difference is measured on RealEdit-100 instead (\refSec{realedit});
42 light-stage objects of OLATverse \cite{zhouOLATverseLargescaleRealworld2025}, each under 5 held-out \acp{envmap} with ground-truth relighting composed from its one-light-at-a-time captures, for \taskRelight, where the source image is itself the object relit in the same way under another held-out \ac{envmap};
the 8{,}570 standard pose-transfer test pairs of DeepFashion \cite{liuDeepFashionPoweringRobust2016} for \taskRepose;
and the 9 scenes of Mip-NeRF 360 \cite{barronMipNeRF360Unbounded2022} for \taskReframe, each with one source view and, as targets, the 10 captured views closest to the cameras of our in-the-wild set.

\mysubsection{RealEdit-100 for the \taskLoc Image Difference}{realedit}
No established benchmark for localized editing pairs a region with an edit made by a person: the targets of MagicBrush \cite{zhangMagicBrushManuallyAnnotated2023} and HumanEdit \cite{baiHumanEditHighQualityHumanRewarded2024} are DALL-E 2 outputs, GIER \cite{shiBenchmarkBaselineLanguageDriven2020} excludes additions and is mostly global retouching, and the human edits of RealEdit \cite{sushkoRealEditRedditEdits2025} come without a region.
For the image difference of \taskLoc, we therefore build RealEdit-100 from RealEdit, whose test split pairs real edit requests from r/PhotoshopRequest with the edit a person made for each.

\myparagraph{Construction.}
We keep the requests whose instruction starts with a local-edit verb (\eg, remove, add, replace, change) and align each human edit to its source, by resizing when the aspect ratios match and by a SIFT homography otherwise.
At $512$ pixels, the change region is where the blurred per-pixel difference exceeds $30/255$, cleaned by morphological opening and closing, with holes filled.
A pair is kept only if this region covers $1\%$ to $40\%$ of a square crop around it and fewer than $2\%$ of the other pixels change by more than $10/255$, which removes global regrades and misaligned edits.
The trimap follows our training rules (\refTab{trimap_rules}).
For remove and change requests, white is the change region and gray a $15$-pixel band around it, as in the halo rule.
Add requests have no white in training, so their gray is the convex hull of the change region, grown by the larger of $16$ pixels and a quarter of the square root of the hull area, and does not trace the added object.
Of the $374$ pairs left, we drop those that change a real person's identity, rely on context from the Reddit thread, are vague, or ask for restoration, transparency, or a new style, and sample $100$ cases balanced over remove, add, and change ($34$, $33$, $33$).

\myparagraph{Image difference.}
We measure the image difference with DreamSim \cite{fuDreamSimLearningNew2023} between the output and the human edit on tiles at the native resolution: both $512$-pixel images are cut into a $3 \times 3$ grid of $224$-pixel tiles, DreamSim's input size, and the distances of the nine tiles are averaged.
Resizing the whole image to $224$ pixels, as DreamSim otherwise does, averages away fine texture, so that an editor that re-synthesizes the texture of the unedited image, \eg, grass, skin, or hatching, would go unpenalized.
For the same reason, Overpainting is run at $512$ pixels, like all other methods, rather than at its authors' $1{,}024$.

\mysubsection{\taskRepose Ground Truth of DeepFashion}{deepfashiongt}
\mycfigure[-2mm]{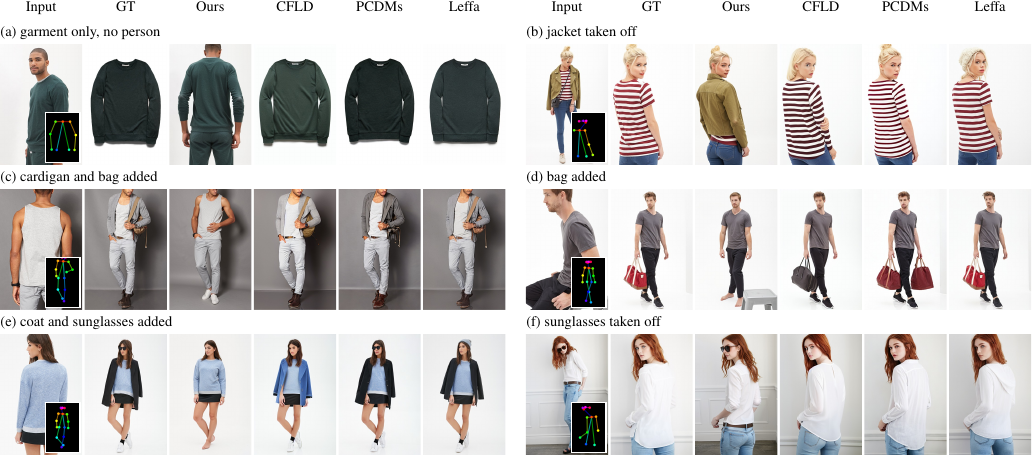}{DeepFashion test pairs whose ground truth (GT) differs from the input in more than the pose; the label above each case states what the GT changes. The target pose is an inset on the input.}
On DeepFashion, CFLD, PCDMs, and Leffa are closer to the ground truth than ours (\refSec{quantitative}), but they preserve the person of the source far worse: our identity distance to the source (ID-Sim \cite{chaeIDSimIdentityFocusedSimilarity2026}, lower is better) is $0.167$, against $0.227$ to $0.307$ for every task-specific baseline (\refTab{reposing}).
Part of their advantage in fidelity comes from ground truth that changes more than the pose.

Each test pair takes two photos of one catalogue item from the same shoot, between which the model is often styled differently.
We label the garments and accessories (bag, hat, sunglasses, scarf) in all $3{,}144$ photos of the test pairs: in $1{,}418$ of the $8{,}570$ pairs ($17\%$), the target shows different garments ($678$), different accessories ($672$), or the garment alone without a person ($68$).

An edit that keeps the outfit of the source cannot match these targets, yet the baselines reproduce them (\refFig{gt_mismatch}): they turn the person into a product shot, take off a jacket or sunglasses the source wears, and add a cardigan, a coat, or a bag that the source does not show, often together with the shoes of the target, which lie outside the source photo.
They have thus learned how DeepFashion styles each kind of item in each view, and partly the items themselves: for $58\%$ of the test pairs, the training split contains photos of the same item in another color, \eg, those of \refFig{gt_mismatch}~(e) show the same coat and sunglasses.
On these $1{,}418$ pairs, our DreamSim to the ground truth is $0.187$ \vs $0.109$ to $0.141$ for the baselines, almost twice the gap to the closest baseline on the other pairs ($0.078$ \vs $0.043$).

\mysection{Additional Results}{results}
\mysubsection{Per-Task Results}{pertask}
\begin{table*}[t]
\centering
\caption{\taskLoc results on in-the-wild images (1K cases), on the 180 cases of Overpainting (OP-180), and on RealEdit-100 (\refSec{realedit}). Accuracy is the macro F1 score between the trimap, with gray ignored, and the edit mask estimated by BiRefNet \cite{zhengBilateralReferenceHighResolution2024}. Fidelity is the DreamSim distance to the human edit, averaged over $224$-pixel tiles.}
\label{tab:localizing}
\vspace{-3mm}
\scriptsize
\renewcommand{\arraystretch}{0.95}
\ifdefined\tabfitbox\else\newsavebox{\tabfitbox}\fi
\def\tabbody{%
\toprule
 & \multicolumn{3}{c}{\textbf{In-the-wild images}} & \multicolumn{3}{c}{\textbf{OP-180}} & \multicolumn{4}{c}{\textbf{RealEdit-100}} \\
\cmidrule(lr){2-4} \cmidrule(lr){5-7} \cmidrule(l){8-11}
 & \multicolumn{2}{c}{\textbf{Quality}} & \multicolumn{1}{c}{\textbf{Accuracy}} & \multicolumn{2}{c}{\textbf{Quality}} & \multicolumn{1}{c}{\textbf{Accuracy}} & \multicolumn{2}{c}{\textbf{Quality}} & \multicolumn{1}{c}{\textbf{Accuracy}} & \multicolumn{1}{c}{\textbf{Fidelity}} \\
\cmidrule(lr){2-3} \cmidrule(lr){4-4} \cmidrule(lr){5-6} \cmidrule(lr){7-7} \cmidrule(lr){8-9} \cmidrule(lr){10-10} \cmidrule(l){11-11}
\textbf{Method} & \textbf{EHF}$\uparrow$ & \textbf{ER}$\uparrow$ & \textbf{F1}$\uparrow$ & \textbf{EHF}$\uparrow$ & \textbf{ER}$\uparrow$ & \textbf{F1}$\uparrow$ & \textbf{EHF}$\uparrow$ & \textbf{ER}$\uparrow$ & \textbf{F1}$\uparrow$ & \textbf{DreamSim}$\downarrow$ \\
\midrule
FLUX & 59.1 & 0.995 & 0.623 & 56.9 & 0.933 & 0.410 & 58.5 & 1.309 & 0.869 & 0.115 \\
FLUX + map & 60.0 & 0.884 & 0.652 & 59.5 & 1.114 & 0.499 & \third{58.6} & 1.081 & 0.805 & 0.153 \\
Qwen & 59.4 & \second{1.086} & 0.619 & 59.5 & 1.093 & 0.466 & \first{58.8} & \second{1.355} & 0.802 & 0.128 \\
Qwen + map & 60.2 & 1.042 & 0.821 & \first{60.9} & \third{1.132} & 0.839 & 58.1 & 1.140 & 0.839 & 0.138 \\
NanoBanana & \second{60.4} & \first{1.206} & 0.799 & 60.1 & \second{1.152} & 0.591 & 58.2 & 1.311 & 0.844 & 0.133 \\
NanoBanana + map & \first{60.5} & \third{1.066} & 0.841 & \third{60.4} & 1.007 & 0.706 & 58.1 & 1.279 & 0.896 & 0.123 \\
\midrule
Overpainting & \third{60.3} & 0.725 & 0.921 & \second{60.7} & 0.956 & 0.913 & 58.1 & 0.825 & 0.926 & 0.120 \\
BrushNetX & 56.9 & 0.117 & \second{0.963} & 59.5 & -0.218 & 0.908 & 55.8 & 0.418 & \second{0.977} & 0.165 \\
SDEdit & 58.4 & -0.041 & \first{0.980} & 60.1 & 0.452 & \first{0.968} & 57.6 & 0.283 & \first{0.981} & 0.149 \\
\midrule
Ours ($w{=}0.25$) & 58.3 & 0.941 & 0.604 & 58.9 & 1.103 & 0.591 & \third{58.6} & \third{1.323} & 0.886 & \third{0.108} \\
Ours ($w{=}0.5$) & 59.7 & 0.993 & 0.793 & 60.0 & \first{1.194} & 0.767 & \second{58.7} & \first{1.356} & 0.928 & \first{0.104} \\
Ours ($w{=}0.75$) & 60.1 & 1.028 & 0.916 & 60.3 & 1.121 & 0.881 & 58.5 & 1.246 & 0.947 & \second{0.106} \\
\textbf{Ours} ($w{=}1$) & 60.0 & 0.954 & 0.952 & \third{60.4} & 1.051 & \third{0.923} & 58.3 & 1.175 & \third{0.950} & 0.110 \\
Ours ($w{=}1.25$) & 59.9 & 0.856 & \second{0.963} & \third{60.4} & 0.925 & \second{0.936} & 58.2 & 1.038 & \third{0.950} & 0.118 \\
\midrule
Ours w/o \ac{dmd} & 58.8 & -0.267 & 0.951 & 61.5 & -0.470 & 0.904 & 56.8 & -0.039 & 0.975 & 0.154 \\
Ours w/o judge & 51.0 & 0.300 & 0.369 & 48.9 & 0.245 & 0.279 & 58.3 & 1.213 & 0.859 & 0.132 \\
\midrule
\ourInit & 55.4 & 0.698 & 0.431 & 56.7 & 0.940 & 0.405 & 58.5 & 1.303 & 0.869 & 0.115 \\
TTG, $K{=}4$, $\eta{=}0.05$, $M{=}4$ & 57.9 & 0.729 & 0.668 & 59.0 & 1.030 & 0.672 & 58.4 & 1.266 & 0.899 & 0.117 \\
TTG, $K{=}8$, $\eta{=}0.03$, $M{=}2$ & 57.8 & 0.685 & 0.682 & 59.2 & 0.950 & 0.711 & 58.3 & 1.117 & 0.899 & 0.118 \\
\bottomrule
}
\setlength{\tabcolsep}{0pt}
\sbox{\tabfitbox}{\begin{tabular}{@{}lcccccccccc}\tabbody\end{tabular}}
\setlength{\tabcolsep}{\dimexpr\tabcolsep+(\textwidth-\wd\tabfitbox)/21\relax}
\sbox{\tabfitbox}{\begin{tabular}{@{}lcccccccccc}\tabbody\end{tabular}}
\setlength{\tabcolsep}{\dimexpr\tabcolsep+(\textwidth-\wd\tabfitbox)/21\relax}
\sbox{\tabfitbox}{\begin{tabular}{@{}lcccccccccc}\tabbody\end{tabular}}
\setlength{\tabcolsep}{\dimexpr\tabcolsep+(\textwidth-\wd\tabfitbox)/21\relax}
\sbox{\tabfitbox}{\begin{tabular}{@{}lcccccccccc}\tabbody\end{tabular}}
\setlength{\tabcolsep}{\dimexpr\tabcolsep+(\textwidth-\wd\tabfitbox)/21\relax}
\begin{tabular}{@{}lcccccccccc}\tabbody\end{tabular}
\end{table*}

\begin{table*}[t]
\centering
\caption{\taskRelight results on in-the-wild images (1K photos) and on OLATverse (42 light-stage objects $\times$ 5 \acp{envmap}, 210 cases). Accuracy compares the target lighting to the lighting estimated from the edit by DiffusionLight-Turbo \cite{chinchuthakunDiffusionLightTurboAcceleratedLight2026}: the SSIM between renderings of a diffuse and a glossy ball under the two, averaged over the two materials (SSIM), the cosine similarity of their \ac{sh} coefficients (Cos.), and the MSE of their \ac{sh} DC terms (DC). Fidelity is measured against the ground-truth OLAT relighting.}
\label{tab:relighting}
\vspace{-3mm}
\scriptsize
\renewcommand{\arraystretch}{0.95}
\ifdefined\tabfitbox\else\newsavebox{\tabfitbox}\fi
\def\tabbody{%
\toprule
 & \multicolumn{5}{c}{\textbf{In-the-wild images}} & \multicolumn{9}{c}{\textbf{OLATverse}} \\
\cmidrule(lr){2-6} \cmidrule(l){7-15}
 & \multicolumn{2}{c}{\textbf{Quality}} & \multicolumn{3}{c}{\textbf{Accuracy}} & \multicolumn{2}{c}{\textbf{Quality}} & \multicolumn{3}{c}{\textbf{Accuracy}} & \multicolumn{4}{c}{\textbf{Fidelity}} \\
\cmidrule(lr){2-3} \cmidrule(lr){4-6} \cmidrule(lr){7-8} \cmidrule(lr){9-11} \cmidrule(l){12-15}
\textbf{Method} & \textbf{EHF}$\uparrow$ & \textbf{ER}$\uparrow$ & \textbf{SSIM}$\uparrow$ & \textbf{Cos.}$\uparrow$ & \textbf{DC}$\downarrow$ & \textbf{EHF}$\uparrow$ & \textbf{ER}$\uparrow$ & \textbf{SSIM}$\uparrow$ & \textbf{Cos.}$\uparrow$ & \textbf{DC}$\downarrow$ & \textbf{PSNR}$\uparrow$ & \textbf{SSIM}$\uparrow$ & \textbf{LPIPS}$\downarrow$ & \textbf{DreamSim}$\downarrow$ \\
\midrule
FLUX & 57.6 & 0.268 & 0.9269 & 0.576 & \second{0.279} & 57.1 & -0.404 & 0.9143 & 0.445 & \first{0.783} & 11.66 & 0.525 & 0.119 & 0.206 \\
FLUX + map & 50.9 & -0.091 & \third{0.9321} & \first{0.616} & \first{0.252} & 51.2 & -0.766 & 0.9203 & \third{0.499} & 0.856 & 12.14 & 0.450 & 0.145 & 0.294 \\
Qwen & \second{60.7} & \first{0.549} & 0.9191 & 0.494 & 0.372 & 58.9 & \second{0.207} & 0.9172 & 0.459 & \second{0.811} & 15.18 & \third{0.638} & \second{0.077} & \second{0.117} \\
Qwen + map & 44.8 & -0.607 & \first{0.9334} & \second{0.615} & \third{0.281} & 44.7 & -1.269 & \first{0.9262} & \first{0.533} & 0.979 & 10.83 & 0.398 & 0.163 & 0.408 \\
NanoBanana & 59.2 & 0.417 & 0.9257 & 0.542 & 0.303 & 58.9 & -0.066 & 0.9140 & 0.468 & 0.963 & 14.15 & 0.592 & 0.105 & 0.166 \\
NanoBanana + map & 58.3 & 0.344 & 0.9233 & 0.544 & 0.295 & \second{59.2} & -0.063 & 0.9173 & \second{0.514} & 0.866 & 14.20 & 0.605 & 0.102 & 0.166 \\
\midrule
DiffusionRenderer & 58.0 & -0.624 & 0.9265 & 0.538 & 0.332 & \second{59.2} & -0.233 & \second{0.9213} & 0.482 & 0.951 & 15.17 & 0.609 & \first{0.076} & 0.118 \\
Neural Gaffer & 59.6 & -0.412 & 0.9209 & 0.519 & 0.413 & 59.1 & -0.403 & 0.9196 & 0.471 & 0.998 & \first{18.70} & 0.630 & 0.085 & \first{0.099} \\
RelightFormer & 57.1 & -0.629 & 0.9209 & 0.519 & 0.312 & 58.6 & -0.358 & \third{0.9208} & 0.471 & 1.024 & 12.71 & 0.550 & 0.099 & 0.157 \\
\midrule
Ours ($w{=}0.25$) & 60.6 & \second{0.529} & 0.9177 & 0.479 & 0.394 & \first{59.4} & 0.189 & 0.9153 & 0.441 & \third{0.823} & 15.24 & 0.580 & 0.112 & 0.151 \\
Ours ($w{=}0.5$) & \first{60.8} & \third{0.501} & 0.9220 & 0.511 & 0.383 & \second{59.2} & \first{0.215} & 0.9173 & 0.456 & 0.862 & 16.18 & 0.629 & 0.090 & 0.132 \\
Ours ($w{=}0.75$) & \second{60.7} & 0.437 & 0.9276 & 0.554 & 0.373 & \second{59.2} & \third{0.200} & 0.9196 & 0.482 & 0.862 & \second{16.74} & \first{0.666} & \second{0.077} & \second{0.117} \\
\textbf{Ours} ($w{=}1$) & 60.1 & 0.336 & 0.9315 & 0.588 & 0.366 & \second{59.2} & 0.123 & 0.9201 & 0.488 & 0.870 & \third{16.55} & \second{0.654} & 0.078 & 0.121 \\
Ours ($w{=}1.25$) & 58.8 & 0.179 & \second{0.9333} & \third{0.607} & 0.361 & 58.9 & 0.005 & 0.9199 & 0.485 & 0.879 & 16.16 & 0.616 & 0.084 & 0.136 \\
\midrule
Ours w/o \ac{dmd} & 34.1 & -1.742 & 0.9389 & 0.640 & 0.326 & 44.0 & -1.639 & 0.9189 & 0.468 & 1.092 & 9.57 & 0.413 & 0.189 & 0.491 \\
Ours w/o judge & 60.2 & 0.438 & 0.9116 & 0.441 & 0.458 & 58.9 & 0.155 & 0.9119 & 0.421 & 0.694 & 11.85 & 0.482 & 0.126 & 0.187 \\
\midrule
\ourInit & 60.5 & 0.571 & 0.9205 & 0.482 & 0.475 & 59.2 & 0.145 & 0.9048 & 0.371 & 0.660 & 13.24 & 0.489 & 0.122 & 0.195 \\
TTG, $K{=}4$, $\eta{=}0.03$, $M{=}4$ & 58.9 & 0.352 & 0.9294 & 0.584 & 0.438 & 57.8 & -0.087 & 0.9196 & 0.490 & 0.821 & 12.41 & 0.493 & 0.118 & 0.198 \\
TTG, $K{=}8$, $\eta{=}0.03$, $M{=}2$ & 56.2 & 0.144 & 0.9329 & 0.614 & 0.356 & 56.1 & -0.334 & 0.9221 & 0.505 & 0.895 & 12.31 & 0.446 & 0.134 & 0.230 \\
\bottomrule
}
\setlength{\tabcolsep}{0pt}
\sbox{\tabfitbox}{\begin{tabular}{@{}lcccccccccccccc}\tabbody\end{tabular}}
\setlength{\tabcolsep}{\dimexpr\tabcolsep+(\textwidth-\wd\tabfitbox)/29\relax}
\sbox{\tabfitbox}{\begin{tabular}{@{}lcccccccccccccc}\tabbody\end{tabular}}
\setlength{\tabcolsep}{\dimexpr\tabcolsep+(\textwidth-\wd\tabfitbox)/29\relax}
\sbox{\tabfitbox}{\begin{tabular}{@{}lcccccccccccccc}\tabbody\end{tabular}}
\setlength{\tabcolsep}{\dimexpr\tabcolsep+(\textwidth-\wd\tabfitbox)/29\relax}
\sbox{\tabfitbox}{\begin{tabular}{@{}lcccccccccccccc}\tabbody\end{tabular}}
\setlength{\tabcolsep}{\dimexpr\tabcolsep+(\textwidth-\wd\tabfitbox)/29\relax}
\begin{tabular}{@{}lcccccccccccccc}\tabbody\end{tabular}
\end{table*}

\begin{table*}[t]
\centering
\caption{\taskRepose results on in-the-wild images (1K COCO photos) and on DeepFashion (8{,}570 standard pose-transfer pairs). Accuracy is the normalized keypoint distance between the target pose and the pose estimated by RTMPose \cite{jiangRTMPoseRealTimeMultiPerson2023}. On DeepFashion, Fidelity is measured against the ground-truth target images at $512\times352$, and ID-Sim \cite{chaeIDSimIdentityFocusedSimilarity2026} is the identity distance between the edit and the source.}
\label{tab:reposing}
\vspace{-3mm}
\scriptsize
\renewcommand{\arraystretch}{0.95}
\ifdefined\tabfitbox\else\newsavebox{\tabfitbox}\fi
\def\tabbody{%
\toprule
 & \multicolumn{3}{c}{\textbf{In-the-wild images}} & \multicolumn{8}{c}{\textbf{DeepFashion}} \\
\cmidrule(lr){2-4} \cmidrule(l){5-12}
 & \multicolumn{2}{c}{\textbf{Quality}} & \multicolumn{1}{c}{\textbf{Accuracy}} & \multicolumn{2}{c}{\textbf{Quality}} & \multicolumn{1}{c}{\textbf{Accuracy}} & \multicolumn{5}{c}{\textbf{Fidelity}} \\
\cmidrule(lr){2-3} \cmidrule(lr){4-4} \cmidrule(lr){5-6} \cmidrule(lr){7-7} \cmidrule(l){8-12}
\textbf{Method} & \textbf{EHF}$\uparrow$ & \textbf{ER}$\uparrow$ & \textbf{Dist.}$\downarrow$ & \textbf{EHF}$\uparrow$ & \textbf{ER}$\uparrow$ & \textbf{Dist.}$\downarrow$ & \textbf{SSIM}$\uparrow$ & \textbf{LPIPS}$\downarrow$ & \textbf{PSNR}$\uparrow$ & \textbf{DreamSim}$\downarrow$ & \textbf{ID-Sim}$\downarrow$ \\
\midrule
FLUX & 57.2 & 0.383 & 0.123 & 56.0 & 0.503 & 0.136 & 0.6216 & 0.4395 & 12.10 & 0.1773 & 0.1381 \\
FLUX + map & 58.1 & 0.466 & 0.046 & 55.1 & 0.487 & 0.056 & 0.6839 & 0.2943 & 14.56 & 0.1460 & 0.1537 \\
Qwen & \first{59.8} & \first{0.783} & 0.100 & 56.5 & 0.645 & 0.128 & 0.6421 & 0.4163 & 12.35 & 0.1671 & 0.1393 \\
Qwen + map & \second{59.5} & \third{0.723} & 0.065 & 54.7 & 0.527 & 0.034 & 0.7082 & 0.2380 & 15.84 & 0.1196 & 0.1571 \\
NanoBanana & 58.8 & 0.648 & 0.106 & \first{57.1} & \third{0.699} & 0.139 & 0.6402 & 0.4161 & 12.17 & 0.1583 & \first{0.0969} \\
NanoBanana + map & 57.8 & 0.540 & 0.108 & \second{56.8} & \second{0.751} & 0.129 & 0.6538 & 0.3950 & 12.51 & 0.1537 & \second{0.1028} \\
\midrule
CFLD & 35.4 & -1.750 & 0.065 & 51.7 & 0.038 & 0.020 & \first{0.7388} & \third{0.1969} & \second{17.25} & \third{0.1102} & 0.3068 \\
PCDMs & 36.5 & -1.860 & 0.082 & 52.7 & 0.157 & 0.020 & \third{0.7261} & \second{0.1892} & \third{17.05} & \second{0.0880} & 0.2265 \\
PCDMs-Ext & 54.7 & -1.078 & 0.057 & 50.3 & -0.364 & 0.028 & 0.6901 & 0.2839 & 15.30 & 0.1804 & 0.2990 \\
Leffa & 42.2 & -1.723 & 0.052 & 52.6 & 0.271 & 0.024 & \second{0.7361} & \first{0.1751} & \first{18.00} & \first{0.0789} & 0.2274 \\
\midrule
Ours ($w{=}0.25$) & \third{59.3} & \second{0.762} & 0.054 & \third{56.7} & \first{0.801} & 0.127 & 0.6650 & 0.3337 & 13.79 & 0.1608 & \third{0.1136} \\
Ours ($w{=}0.5$) & 58.8 & 0.657 & 0.032 & 55.2 & 0.596 & 0.056 & 0.6864 & 0.2742 & 14.92 & 0.1310 & 0.1429 \\
Ours ($w{=}0.75$) & 58.4 & 0.570 & \third{0.019} & 54.4 & 0.491 & \third{0.019} & 0.6973 & 0.2518 & 15.41 & 0.1230 & 0.1591 \\
\textbf{Ours} ($w{=}1$) & 57.9 & 0.474 & \second{0.014} & 54.0 & 0.428 & \second{0.014} & 0.6985 & 0.2495 & 15.49 & 0.1273 & 0.1673 \\
Ours ($w{=}1.25$) & 57.2 & 0.278 & \first{0.013} & 53.3 & 0.254 & \first{0.013} & 0.6948 & 0.2569 & 15.41 & 0.1445 & 0.1877 \\
\midrule
Ours w/o \ac{dmd} & 34.8 & -1.815 & 0.010 & 36.3 & -1.760 & 0.010 & 0.5165 & 0.6655 & 6.74 & 0.6025 & 0.8748 \\
Ours w/o judge & 58.2 & 0.477 & 0.136 & 57.5 & 0.815 & 0.253 & 0.5845 & 0.5160 & 11.02 & 0.2260 & 0.1031 \\
\midrule
\ourInit & 59.3 & 0.682 & 0.103 & 60.3 & 1.013 & 0.249 & 0.6116 & 0.4764 & 11.71 & 0.2037 & 0.0379 \\
TTG, $K{=}4$, $\eta{=}0.05$, $M{=}4$ & 59.2 & 0.562 & 0.072 & 57.4 & 0.718 & 0.145 & 0.6449 & 0.4231 & 12.50 & 0.1964 & 0.1145 \\
TTG, $K{=}8$, $\eta{=}0.03$, $M{=}2$ & 58.5 & 0.465 & 0.071 & 56.5 & 0.642 & 0.135 & 0.6374 & 0.4273 & 12.38 & 0.2044 & 0.1322 \\
\bottomrule
}
\setlength{\tabcolsep}{0pt}
\sbox{\tabfitbox}{\begin{tabular}{@{}lccccccccccc}\tabbody\end{tabular}}
\setlength{\tabcolsep}{\dimexpr\tabcolsep+(\textwidth-\wd\tabfitbox)/23\relax}
\sbox{\tabfitbox}{\begin{tabular}{@{}lccccccccccc}\tabbody\end{tabular}}
\setlength{\tabcolsep}{\dimexpr\tabcolsep+(\textwidth-\wd\tabfitbox)/23\relax}
\sbox{\tabfitbox}{\begin{tabular}{@{}lccccccccccc}\tabbody\end{tabular}}
\setlength{\tabcolsep}{\dimexpr\tabcolsep+(\textwidth-\wd\tabfitbox)/23\relax}
\sbox{\tabfitbox}{\begin{tabular}{@{}lccccccccccc}\tabbody\end{tabular}}
\setlength{\tabcolsep}{\dimexpr\tabcolsep+(\textwidth-\wd\tabfitbox)/23\relax}
\begin{tabular}{@{}lccccccccccc}\tabbody\end{tabular}
\end{table*}

\begin{table*}[t]
\centering
\caption{\taskReframe results on in-the-wild images (100 photos $\times$ 10 cameras) and on Mip-NeRF 360 (9 scenes $\times$ 10 cameras, 90 cases with ground-truth views). Accuracy is the geodesic rotation error and the translation direction error, in degrees, between the target camera and the relative pose estimated by VGGT \cite{wangVGGTVisualGeometry2025}. Fidelity is measured against the ground-truth views.}
\label{tab:reframing}
\vspace{-3mm}
\scriptsize
\renewcommand{\arraystretch}{0.95}
\ifdefined\tabfitbox\else\newsavebox{\tabfitbox}\fi
\def\tabbody{%
\toprule
 & \multicolumn{4}{c}{\textbf{In-the-wild images}} & \multicolumn{8}{c}{\textbf{Mip-NeRF 360}} \\
\cmidrule(lr){2-5} \cmidrule(l){6-13}
 & \multicolumn{2}{c}{\textbf{Quality}} & \multicolumn{2}{c}{\textbf{Accuracy}} & \multicolumn{2}{c}{\textbf{Quality}} & \multicolumn{2}{c}{\textbf{Accuracy}} & \multicolumn{4}{c}{\textbf{Fidelity}} \\
\cmidrule(lr){2-3} \cmidrule(lr){4-5} \cmidrule(lr){6-7} \cmidrule(lr){8-9} \cmidrule(l){10-13}
\textbf{Method} & \textbf{EHF}$\uparrow$ & \textbf{ER}$\uparrow$ & \textbf{Rot.}$\downarrow$ & \textbf{Trans.}$\downarrow$ & \textbf{EHF}$\uparrow$ & \textbf{ER}$\uparrow$ & \textbf{Rot.}$\downarrow$ & \textbf{Trans.}$\downarrow$ & \textbf{PSNR}$\uparrow$ & \textbf{SSIM}$\uparrow$ & \textbf{LPIPS}$\downarrow$ & \textbf{DreamSim}$\downarrow$ \\
\midrule
FLUX & 62.0 & 1.155 & 27.5 & 93.2 & 62.6 & \first{1.404} & 29.4 & 90.3 & 10.74 & 0.142 & 0.660 & 0.235 \\
FLUX + map & 59.9 & 0.055 & 25.6 & 91.1 & 63.3 & 0.628 & 24.1 & 89.4 & 10.82 & 0.149 & 0.628 & 0.296 \\
Qwen & \third{62.7} & \first{1.319} & 24.6 & 69.3 & 61.4 & 1.130 & 35.1 & 42.9 & \third{11.15} & 0.170 & 0.633 & 0.248 \\
Qwen + map & 55.5 & -0.029 & 26.1 & 79.5 & 47.2 & -0.679 & 41.2 & 74.9 & 8.22 & \first{0.218} & 0.848 & 0.511 \\
NanoBanana & 62.4 & \second{1.253} & 28.2 & 87.6 & 63.1 & 1.163 & 25.6 & 75.0 & 9.99 & 0.174 & 0.635 & 0.214 \\
NanoBanana + map & 61.7 & \third{1.233} & 35.0 & 86.3 & 62.6 & 1.141 & 28.1 & 84.5 & 9.67 & 0.169 & 0.642 & 0.226 \\
\midrule
JoyAI & 58.9 & 0.818 & 27.0 & 51.8 & 58.5 & 0.659 & 30.7 & 31.6 & 10.79 & \third{0.185} & 0.664 & 0.287 \\
SEVA & 59.1 & 0.261 & 9.4 & 24.9 & 57.8 & 0.402 & \first{3.0} & 11.0 & \first{11.85} & \second{0.212} & \second{0.570} & 0.239 \\
DepthSplat & 57.5 & -0.473 & 11.8 & 28.9 & 55.2 & -0.518 & \second{3.4} & \second{7.8} & 10.32 & 0.121 & 0.649 & 0.339 \\
\midrule
Ours ($w{=}0.25$) & \first{64.3} & 1.213 & 18.8 & 40.3 & \first{64.5} & \second{1.243} & 15.9 & 35.2 & \second{11.19} & 0.159 & 0.591 & 0.179 \\
Ours ($w{=}0.5$) & \second{63.4} & 1.124 & 10.2 & \third{20.0} & \second{64.0} & \third{1.193} & 9.1 & 13.7 & \third{11.15} & 0.162 & \third{0.571} & \third{0.166} \\
Ours ($w{=}0.75$) & 62.5 & 1.009 & \second{7.5} & \first{17.5} & \third{63.5} & 1.139 & 6.6 & \third{7.9} & 11.04 & 0.160 & \first{0.568} & \first{0.157} \\
\textbf{Ours} ($w{=}1$) & 61.6 & 0.832 & \first{7.4} & \second{18.2} & 63.0 & 1.065 & 5.5 & \first{7.3} & 10.92 & 0.159 & 0.574 & \second{0.160} \\
Ours ($w{=}1.25$) & 60.8 & 0.631 & \third{8.1} & 20.1 & 62.7 & 0.988 & \third{5.2} & 9.6 & 10.84 & 0.158 & 0.580 & 0.172 \\
\midrule
Ours w/o \ac{dmd} & 55.9 & -0.463 & 11.5 & 33.5 & 59.2 & -0.045 & 10.1 & 32.4 & 10.93 & 0.204 & 0.741 & 0.350 \\
Ours w/o judge & 56.2 & 0.665 & 35.9 & 89.5 & 57.2 & 0.571 & 42.1 & 79.4 & 9.89 & 0.129 & 0.684 & 0.370 \\
\midrule
\ourInit & 61.8 & 1.198 & 26.7 & 90.0 & 63.9 & 1.444 & 24.4 & 92.1 & 10.49 & 0.139 & 0.653 & 0.215 \\
TTG, $K{=}4$, $\eta{=}0.03$, $M{=}2$ & 59.9 & 1.072 & 22.6 & 55.7 & 62.1 & 1.236 & 15.8 & 36.2 & 10.17 & 0.145 & 0.650 & 0.226 \\
TTG, $K{=}8$, $\eta{=}0.03$, $M{=}2$ & 57.7 & 0.804 & 23.1 & 52.9 & 61.1 & 1.076 & 16.9 & 29.2 & 9.37 & 0.130 & 0.657 & 0.256 \\
\bottomrule
}
\setlength{\tabcolsep}{0pt}
\sbox{\tabfitbox}{\begin{tabular}{@{}lcccccccccccc}\tabbody\end{tabular}}
\setlength{\tabcolsep}{\dimexpr\tabcolsep+(\textwidth-\wd\tabfitbox)/25\relax}
\sbox{\tabfitbox}{\begin{tabular}{@{}lcccccccccccc}\tabbody\end{tabular}}
\setlength{\tabcolsep}{\dimexpr\tabcolsep+(\textwidth-\wd\tabfitbox)/25\relax}
\sbox{\tabfitbox}{\begin{tabular}{@{}lcccccccccccc}\tabbody\end{tabular}}
\setlength{\tabcolsep}{\dimexpr\tabcolsep+(\textwidth-\wd\tabfitbox)/25\relax}
\sbox{\tabfitbox}{\begin{tabular}{@{}lcccccccccccc}\tabbody\end{tabular}}
\setlength{\tabcolsep}{\dimexpr\tabcolsep+(\textwidth-\wd\tabfitbox)/25\relax}
\begin{tabular}{@{}lcccccccccccc}\tabbody\end{tabular}
\end{table*}

\refTab{localizing}, \refTab{relighting}, \refTab{reposing}, and \refTab{reframing} break \refFig{results} down per task and per test set, with all metrics and our model at every \ac{lora} weight $w$.
In each table, Quality is the edit quality, scored by EditReward (ER) and, in addition to \refFig{results}, by EditHF (EHF) \cite{xuEditHF1MMillionScaleRich2026}; Accuracy is the control accuracy, measured with perception networks other than those of our judges; and Fidelity compares the edits to the ground truth of the established test set with PSNR, SSIM, LPIPS \cite{zhangUnreasonableEffectivenessDeep2018}, and DreamSim \cite{fuDreamSimLearningNew2023}.
Ours ($w{=}\cdot$) scales every \ac{lora} update of the same checkpoint by $w$ at inference, $w{=}1$ being our default, and the top three results per column among the baselines and our model are shaded from dark (best) to light.
Below them, each table lists the loss ablation (\refSec{ablation}) and test-time guidance with our judges (TTG, \refSec{ttg}).

As in \refSec{experiments}, the general baselines (FLUX, Qwen, and NanoBanana) cannot read our condition maps, so we give them a detailed text prompt, alone or with the condition map as an additional reference image (+ map).
This prompt states the instruction and describes the target condition in words (the region, the lighting direction, softness, color, and brightness, the pose, or the camera move) and, with the map, how to read the map.
For budget reasons, we run NanoBanana on the first 200 cases of each in-the-wild set and the first 30 cases of OLATverse, DeepFashion, and Mip-NeRF 360, use the outputs released by the Overpainting authors on OP-180, and average over the cases it did not refuse.
Among the task-specific baselines, DepthSplat needs at least two posed views, so we give it the source image twice at the same pose: its depth then comes from its monocular branch, we set the scene scale from the median depth at the image center, and areas the source does not see render black.

The trends of \refFig{results} hold on each test set, with the following differences.
On \taskLoc, our F1 is higher than that of Overpainting on all three test sets at a higher EditReward, and only SDEdit, and BrushNetX on in-the-wild images and RealEdit-100, reach a higher F1, at an EditReward of at most $0.45$; on RealEdit-100, ours is the closest to the human edits (DreamSim $0.110$, \vs $0.115$ for FLUX and $0.120$ for Overpainting).
On \taskRelight, FLUX + map and Qwen + map reach a slightly higher SSIM than ours on both test sets, as do DiffusionRenderer and RelightFormer on the isolated objects of OLATverse, all at a lower EditReward.
On \taskRepose, the task-specific baselines are competitive in control accuracy on DeepFashion, on which most of them are trained, but fail on in-the-wild images, with an EditReward of at most $-1.08$; our keypoint distance is $0.014$ on both test sets.
On \taskReframe, SEVA and DepthSplat reach a lower rotation error than ours on Mip-NeRF 360 ($3.0\degree$ and $3.4\degree$ \vs $5.5\degree$), while our translation direction error is the lowest there, and on in-the-wild images both our errors are lower than those of every baseline.

\mysubsection{LoRA Weight Pareto Front per Test Set}{loraweight}
\mycfigure{scatter_sets}{Edit quality versus control accuracy as in \refFig{results}, separately on in-the-wild images (top) and on the established test set of each task (bottom); top right is better.}
\refFig{scatter_sets} splits the Pareto front of \refFig{results}, which pools the two test sets, per test set.
On both, it follows the pooled trend: lowering $w$ trades control accuracy for edit quality, and raising it to $1.25$ yields little further control accuracy at a steep drop in edit quality.
On in-the-wild images of \taskReframe, $w=0.75$ already reaches the control accuracy of $w=1$.

\mysubsection{User Study per Test Set}{userstudydetails}
\definecolor{negstrong}{RGB}{204,46,74}
\definecolor{negmed}{RGB}{209,104,122}
\definecolor{neglight}{RGB}{214,162,171}
\definecolor{neutral}{RGB}{219,219,219}
\definecolor{poslight}{RGB}{174,203,181}
\definecolor{posmed}{RGB}{129,187,143}
\definecolor{posstrong}{RGB}{84,171,105}

\newcommand{\NS}{\cellcolor{negstrong}\strut}
\newcommand{\NM}{\cellcolor{negmed}\strut}
\newcommand{\NLT}{\cellcolor{neglight}\strut}
\newcommand{\ZZ}{\cellcolor{neutral}\strut}
\newcommand{\PL}{\cellcolor{poslight}\strut}
\newcommand{\PM}{\cellcolor{posmed}\strut}
\newcommand{\PS}{\cellcolor{posstrong}\strut}

\begin{table}[t]
  \centering
  \caption{User study per test set: percentage of trials in which
  participants prefer our edit over each baseline on in-the-wild images
  (Wild) and on the established test set (Est.), on quality and control
  as in \refFig{results}. Stars mark a two-sided binomial
  test against 50\% ($\star$: $p<0.1$, $\star\star$: $p<0.01$).}
  \label{tab:user_study}
  \vspace{-3mm}
  \footnotesize
  \setlength{\tabcolsep}{4.2pt}
  \renewcommand{\arraystretch}{1.05}
  \begin{tabular}{@{}ll cc cc@{}}
    \toprule
    & & \multicolumn{2}{c}{\textbf{Quality} (\%)}
      & \multicolumn{2}{c@{}}{\textbf{Control} (\%)} \\
    \cmidrule(lr){3-4} \cmidrule(l){5-6}
    \textbf{Task} & \textbf{Ours vs.} & \textbf{Wild} & \textbf{Est.} & \textbf{Wild} & \textbf{Est.} \\
    \midrule

    \multirow{3}{*}{\taskLoc}
    & BrushNetX
    & \prefcell[2]{73.9}
    & \prefcell[2]{85.7}
    & \prefcell[2]{73.9}
    & \prefcell[2]{85.7} \\

    & Overpainting
    & \prefcell[1]{65.5}
    & \prefcell[0]{53.2}
    & \prefcell[1]{63.8}
    & \prefcell[0]{53.2} \\

    & Qwen + map
    & \prefcell[0]{45.6}
    & \prefcell[0]{45.2}
    & \prefcell[0]{52.6}
    & \prefcell[0]{51.6} \\

    \midrule

    \multirow{3}{*}{\taskRelight}
    & DiffusionRenderer
    & \prefcell[2]{69.4}
    & \prefcell[0]{49.2}
    & \prefcell[2]{69.4}
    & \prefcell[0]{52.5} \\

    & RelightFormer
    & \prefcell[2]{75.0}
    & \prefcell[2]{87.3}
    & \prefcell[2]{88.2}
    & \prefcell[2]{89.1} \\

    & FLUX
    & \prefcell[2]{87.0}
    & \prefcell[2]{90.7}
    & \prefcell[2]{88.4}
    & \prefcell[2]{92.6} \\

    \midrule

    \multirow{3}{*}{\taskRepose}
    & Leffa
    & \prefcell[2]{98.5}
    & \prefcell[0]{54.0}
    & \prefcell[2]{88.1}
    & \prefcell[0]{55.6} \\

    & PCDMs-Ext
    & \prefcell[2]{91.4}
    & \prefcell[2]{85.7}
    & \prefcell[2]{94.3}
    & \prefcell[2]{87.3} \\

    & Qwen + map
    & \prefcell[1]{61.2}
    & \prefcell[0]{46.2}
    & \prefcell[2]{79.1}
    & \prefcell[0]{52.3} \\

    \midrule

    \multirow{3}{*}{\taskReframe}
    & SEVA
    & \prefcell[2]{76.6}
    & \prefcell[2]{86.0}
    & \prefcell[2]{73.4}
    & \prefcell[2]{78.9} \\

    & JoyAI
    & \prefcell[2]{69.6}
    & \prefcell[2]{89.7}
    & \prefcell[1]{67.9}
    & \prefcell[2]{83.8} \\

    & Qwen
    & \prefcell[0]{51.4}
    & \prefcell[0]{55.8}
    & \prefcell[2]{68.6}
    & \prefcell[1]{63.5} \\

    \bottomrule
  \end{tabular}

  \vspace{1mm}

  \begin{minipage}{0.84\columnwidth}
    \centering
    \tiny
    \begin{tabular}{@{}*{7}{p{0.093\linewidth}}@{}}
      \cellcolor{negstrong}\rule{0pt}{1.5ex} &
      \cellcolor{negmed} &
      \cellcolor{neglight} &
      \cellcolor{neutral} &
      \cellcolor{poslight} &
      \cellcolor{posmed} &
      \cellcolor{posstrong} \\
    \end{tabular}

    \vspace{0.6mm}

    \makebox[\linewidth][s]{%
      \footnotesize
      Baseline better
      \hfill
      \hspace{-4mm}
      Parity
      \hfill
      Ours better
    }
  \end{minipage}
\end{table}

\refFig{results} pools the user study over the two test sets of each task.
We sample 25 cases from each test set, and each round of the study shows a participant 60 random comparisons; in total, we collect 1{,}488 judgments from 29 participants.
\refTab{user_study} reports it separately on in-the-wild images and on the established test set.
The entries closest to 50\% are task-specific baselines on the established test set closest to their own training domain, \ie, DiffusionRenderer on the isolated objects of OLATverse and Leffa on DeepFashion, on which it is trained; our method, trained without any paired data, remains on par with them.
On in-the-wild images, in contrast, Leffa wins only 1.5\% and 11.9\% of the trials on quality and control.

\mysubsection{Quantitative Ablation}{ablation}
The ablation rows of \refTab{localizing} to \refTab{reframing} measure the ablation of \refFig{ablation} on all test sets of each task: w/o \ac{dmd} trains with the judge loss only, and w/o judge with the \ac{dmd} loss only.
Without the judge loss, control is lost on every task, \eg, the F1 score on OP-180 drops from $0.923$ to $0.279$, the keypoint distance on DeepFashion grows from $0.014$ to $0.253$, and the translation direction error on Mip-NeRF 360 from $7.3\degree$ to $79.4\degree$.
Its edit quality is on par with or above ours on \taskRelight and \taskRepose, where it changes the source less (identity distance to the source person on DeepFashion: $0.103$ \vs our $0.167$), and below ours on \taskReframe and on two of the three \taskLoc test sets.
Without the DMD loss, control accuracy stays close to ours on \taskLoc and \taskRelight and is higher on \taskRepose, but EditReward drops below zero on every test set and the DreamSim distance to the ground truth grows from $0.110$--$0.160$ to $0.154$--$0.603$: the model exploits the judge with unrealistic images, as in \refFig{ablation}.
On \taskReframe, VGGT finds its camera less accurate than ours on both test sets, although Reloc3r, the network of the judge, finds it more accurate on in-the-wild images (rotation and translation direction errors of $2.4\degree$ and $4.1\degree$ \vs our $4.0\degree$ and $8.1\degree$): the model exploits Reloc3r in a way that does not carry over to VGGT.

\mysubsection{Qualitative Results on Established Test Sets}{benchqualitative}
\begin{figure*}[p]
  \begin{minipage}[t][\dimexpr\textheight-2pt\relax][s]{\linewidth}
  \centering\includegraphics[width=\linewidth]{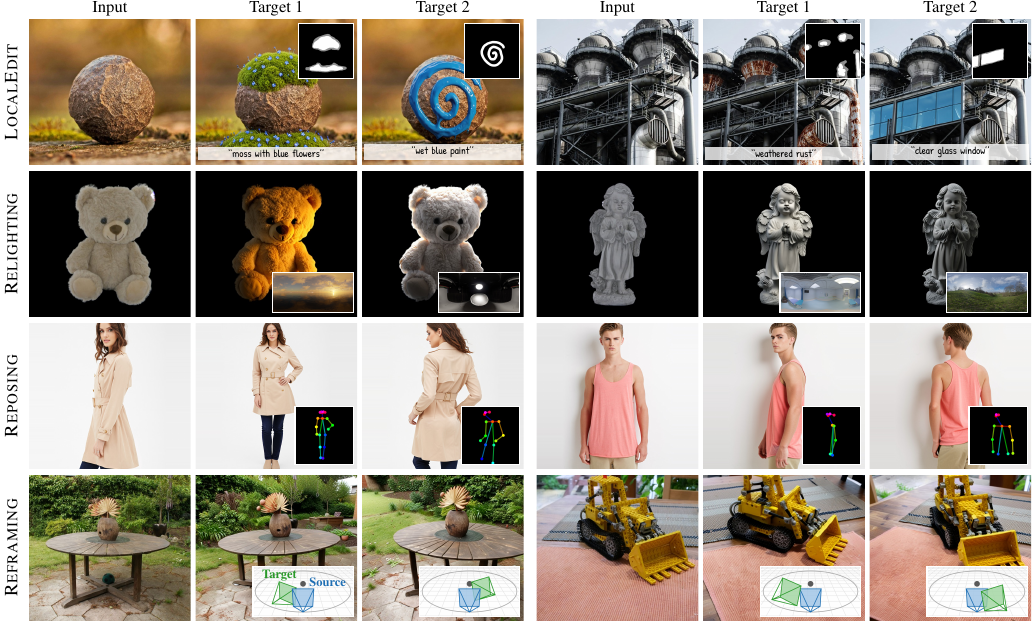}
  \caption{Our results on the established test sets, each input edited under two target conditions shown as insets.}
  \label{fig:qualitative_bench}
  \vfill
  \centering\includegraphics[width=\linewidth]{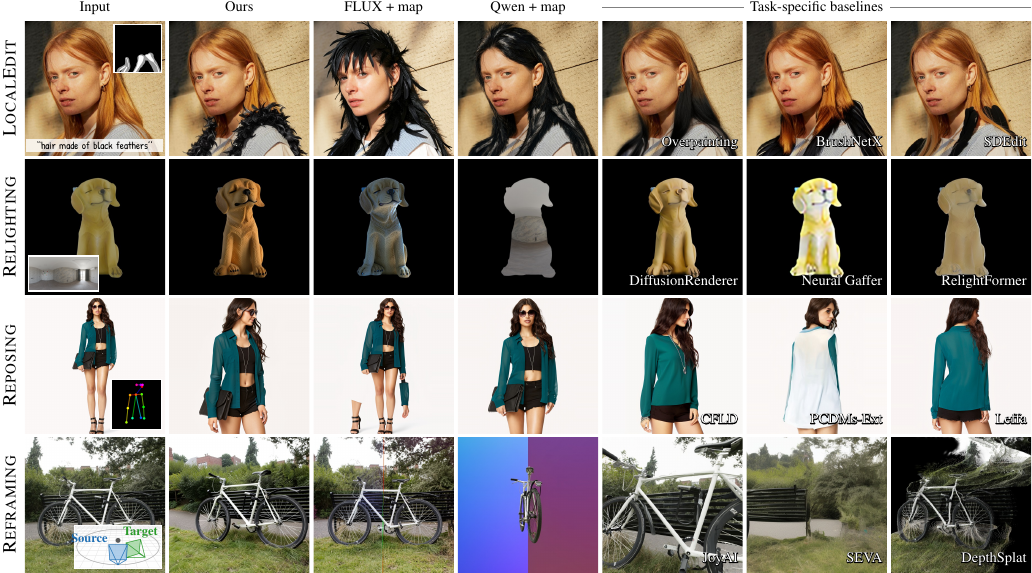}
  \caption{Comparison on the established test sets with general baselines given the condition map (+ map) and three task-specific baselines per task. The target condition is an inset on the input.}
  \label{fig:comparison_bench}
  \end{minipage}
\end{figure*}
Figs.~\ref{fig:qualitative} and~\ref{fig:comparison} show in-the-wild images.
\refFig{qualitative_bench} and \refFig{comparison_bench} show the same for the established test set of each task.

\mysection{Test-Time Guidance with the Same Judges}{ttg}
\begin{table}[t]
\centering
\caption{Inference cost of test-time guidance (TTG) and our model per $512 \times 512$ image on one NVIDIA H100: time in seconds and peak GPU memory in GB. TTG uses the settings of \refTab{localizing} to \refTab{reframing}: $M{=}4$ with $\numSteps{=}4$ ($M{=}2$ on \taskReframe) and $M{=}2$ with $\numSteps{=}8$.}
\label{tab:ttg_cost}
\vspace{-3mm}
\scriptsize
\ifdefined\tabfitbox\else\newsavebox{\tabfitbox}\fi
\def\tabbody{%
\toprule
 & \multicolumn{2}{c}{\taskLoc} & \multicolumn{2}{c}{\taskRelight} & \multicolumn{2}{c}{\taskRepose} & \multicolumn{2}{c}{\taskReframe} \\
\cmidrule(lr){2-3} \cmidrule(lr){4-5} \cmidrule(lr){6-7} \cmidrule(l){8-9}
\textbf{Method} & s & GB & s & GB & s & GB & s & GB \\
\midrule
\ourInit & 0.25 & 8.1 & 0.25 & 8.4 & 0.25 & 8.3 & 0.26 & 9.6 \\
TTG, $\numSteps{=}4$ & 8.44 & 33.9 & 3.80 & 18.8 & 3.73 & 18.4 & 4.50 & 27.7 \\
TTG, $\numSteps{=}8$ & 10.16 & 33.9 & 4.54 & 18.8 & 4.48 & 18.4 & 9.04 & 27.7 \\
\midrule
\textbf{Ours} & 0.41 & 8.6 & 0.38 & 8.4 & 0.42 & 9.1 & 0.42 & 8.8 \\
\bottomrule
}
\setlength{\tabcolsep}{0pt}
\sbox{\tabfitbox}{\begin{tabular}{@{}l*{8}{c}@{}}\tabbody\end{tabular}}
\setlength{\tabcolsep}{\dimexpr\tabcolsep+(\linewidth-\wd\tabfitbox)/16\relax}
\sbox{\tabfitbox}{\begin{tabular}{@{}l*{8}{c}@{}}\tabbody\end{tabular}}
\setlength{\tabcolsep}{\dimexpr\tabcolsep+(\linewidth-\wd\tabfitbox)/16\relax}
\sbox{\tabfitbox}{\begin{tabular}{@{}l*{8}{c}@{}}\tabbody\end{tabular}}
\setlength{\tabcolsep}{\dimexpr\tabcolsep+(\linewidth-\wd\tabfitbox)/16\relax}
\begin{tabular}{@{}l*{8}{c}@{}}\tabbody\end{tabular}
\end{table}

Our judges are differentiable, so one may ask whether training is needed at all.
Training-free guidance methods, such as universal guidance \cite{bansalUniversalGuidanceDiffusion2024} and FreeDoM \cite{yuFreeDoMTrainingFreeEnergyGuided2023}, steer a frozen diffusion model at inference with the gradient of a differentiable loss.
Applied with our judges to the frozen editor \ourInit, such test-time guidance (TTG) would also need no paired data, and no training either.
We therefore compare it with our model, which instead amortizes the same judges into a \ac{lora} by finetuning, on the same editor and with the same judges, in the TTG rows of \refTab{localizing} to \refTab{reframing} and, for the cost, in \refTab{ttg_cost}.
In short, TTG falls far short of our control accuracy on three of the four tasks, and it is an order of magnitude slower on all of them.

\myparagraph{Method.}
TTG runs the sampler of \ourInit, the frozen step-distilled FLUX.2 [klein] 4B that our model is fine-tuned from (\refSec{implementationdetails}), on the source image and the text instruction of each task, \ie, without our \ac{lora} and condition encoder.
At each sampling step, it decodes the predicted clean image, evaluates the judge loss \lossJudge of the task exactly as in training, and moves the noisy latent along the normalized gradient of this loss, back-propagated through the judge, the VAE decoder, and the transformer.
A weight $\eta$ sets the size of this move, and with self-recurrence \cite{bansalUniversalGuidanceDiffusion2024}, each guided step is repeated $M$ more times after re-noising the latent; \ourInit is TTG at $\eta = 0$.
For budget reasons, TTG runs on a random subset of 200 cases of the in-the-wild \taskRelight set and of DeepFashion.

\myparagraph{Choice of the setting.}
Besides the $\numSteps{=}4$ steps that \ourInit is distilled for, and that our model also uses, we try $\numSteps{=}8$ steps of the same flow sampler, which give the guidance twice as many updates.
We tune $\eta$, $M$, and $\numSteps$ on validation sets of about 50 cases per task and fix the rule before generating any test output: take the setting with the best control accuracy among those whose EditReward is at most $0.1$ below that of \ourInit.
On \taskRelight and \taskReframe, where \ourInit barely changes the source and EditReward favors unedited images, no useful setting passes this rule, so we compare against the EditReward of our model instead.
With $\numSteps{=}8$, all tasks use $\eta{=}0.03$ and $M{=}2$, the setting chosen on \taskLoc and \taskRepose.
Stronger guidance than the chosen settings breaks the images.

\myparagraph{Results.}
TTG improves control accuracy over \ourInit on every test set, but on \taskLoc, \taskRepose, and \taskReframe it stays far from our model: on in-the-wild images, the F1 score rises from $0.431$ to at most $0.682$ (ours: $0.952$), the keypoint distance falls from $0.103$ to $0.071$ (ours: $0.014$), and the rotation error falls from $26.7\degree$ to $22.6\degree$ (ours: $7.4\degree$).
On \taskRelight, TTG matches our lighting accuracy, but at a lower edit quality and further from the ground truth (on OLATverse, EditReward $-0.087$ \vs our $0.123$, PSNR $12.41$ \vs $16.55$\,dB).
Part of what TTG gains exploits the judge: on in-the-wild \taskReframe images with $\numSteps{=}8$, the translation direction error read by Reloc3r, the network of the judge, falls to $19.4\degree$, while VGGT still reads $52.9\degree$ (ours: $8.1\degree$ and $18.2\degree$).
Since every guided step back-propagates through the transformer, the VAE decoder, and the judge, TTG takes $3.7$ to $10.2$\,s and up to $34$\,GB of GPU memory per image, against $0.38$ to $0.42$\,s and $9$\,GB for our model.

\mysection{Limitations}{limitations}
\myparagraph{The Objective Does Not Identify the Joint Distribution.}
\refFig{joint} depicts our objective as supervising the edit axis and the control axis separately.
This is an intuition, not a guarantee that the objective recovers the desired conditional distribution $\distModel(\imageEdited \mid \imageSource, \instruction, \condition)$.
\lossDMD (\refEq{dmd}) only matches the distribution of \ourModel marginalized over \condition,
\begin{equation}
  \distModel(\imageEdited \mid \imageSource, \instruction) = \int \distModel(\imageEdited \mid \imageSource, \instruction, \condition) \, q(\condition \mid \imageSource, \instruction) \, \mathrm{d}\condition,
  \label{eq:marginal}
\end{equation}
where $q$ is the distribution from which the target conditions are sampled during training, to that of \ourInit, and \lossJudge scores each edit only on what the perception network of the judge measures.
Matching this marginal and minimizing the judge error does not in general uniquely determine the conditional distribution: two generators can have the same marginal and the same judge loss, yet produce different edits for the same condition.
For example, in \taskRepose, attributes that the pose judge does not measure but that vary under \ourInit, such as the drape of a garment, can be coupled with the target pose in any way, as long as their distribution over all sampled poses matches that of \ourInit.
Moreover, the two terms need not be minimized at once, \eg, when $q$ contains conditions that \ourInit rarely produces, and \lambdaJudge then trades one off against the other.
Our objective is therefore best understood as a regularized optimization in which the judge and the editing prior act as inductive biases, and the solution it reaches also depends on $q$, the initialization from \ourInit, and the \ac{lora} parameterization.
Empirically, attributes left open by the judge are largely kept, \eg, on DeepFashion our identity distance to the source person is lower than that of the task-specific baselines (\refTab{reposing}), but the objective itself does not guarantee it.

\myparagraph{Task-Specific Condition Sampling.}
Although our method needs no paired data, it needs a sampler of target conditions that are realizable for each source image, and building one can require knowledge of the domain.
For example, \taskLoc draws a region with SAM~3 and lets a \ac{vlm} write an instruction that fits it, \taskRepose fits SMPL to the person and perturbs its pose in 3D, and \taskReframe assumes that the source camera orbits the main object.
A sampler that asks for edits the editing prior cannot realize puts the judge loss and the \ac{dmd} loss in conflict, as discussed above.
A new condition modality thus still calls for some task-specific design, albeit of the conditions rather than of paired data, which are far harder to collect.

\myparagraph{Scope of Control.}
Each task has its own \ac{lora} and condition encoder, and whether several of them can be combined at inference, \eg, to repose and relight at once, is untested.
\clearpage %

\end{document}